\documentclass[10pt,twocolumn,letterpaper]{article}

\usepackage{cvpr}

\usepackage{cuted} 

\usepackage{currfile} 

\usepackage{caption} 

\usepackage{tikz}
\usetikzlibrary{arrows.meta,positioning}
\usepackage{float} 
\usepackage{algorithm}
\usepackage[noend]{algpseudocode}
\usepackage{colortbl} 

\usepackage{textcomp} 
\newcommand{\metricup}{\textuparrow}
\newcommand{\metricdown}{\textdownarrow}
\definecolor{phcolor}{rgb}{0.80,0.33,0.00}

\makeatletter
\newcommand{\markpos}[1]{\pdfsavepos\write\@auxout{\string\markposrecord{#1}{\thepage}{\the\pdflastxpos}{\the\pdflastypos}}}
\newcommand{\markposrecord}[4]{}
\makeatother

\usepackage{algorithm}
\usepackage{algpseudocode}
\newcommand{\vx}{\mathbf{x}}
\newcommand{\vq}{\mathbf{q}}
\newcommand{\va}{\mathbf{a}}
\newcommand{\vA}{\mathbf{A}}
\newcommand{\vo}{\mathbf{o}}

\newcommand{\xag}{\vx^{\mathrm{agent}}}
\newcommand{\xwr}{\vx^{\mathrm{wrist}}}

\newcommand{\mth}{$m^{\text{th}}$}
\usepackage{tabularx}

\newcommand{\oursrow}{\rowcolor{orange!15}}

\usepackage{pifont}
\newcommand{\cmark}{\textcolor{green!50!black}{\ding{51}}}
\newcommand{\xmark}{\textcolor{red!70!black}{\ding{55}}}

\usepackage{multirow}

\definecolor{cvprblue}{rgb}{0.21,0.49,0.74}
\usepackage[pagebackref,breaklinks,colorlinks,allcolors=cvprblue]{hyperref}
\usepackage{soul}

\def\confName{CVPR}
\def\confYear{2027}

\title{STAGE-WAM: Hierarchical Generative Replay for \\Continual Robot Learning with World Action Models}

\author{
Youssef Ghallab$^{\dagger}$ \quad
Asif Hanif$^{\dagger}$ \quad
Shreya Shukla \quad
Liang Ma \\
Xiaodan Liang \quad
Fakhri Karray \quad
Ivan Laptev \\[4pt]
{\small Mohamed bin Zayed University of Artificial Intelligence} \\
{\tt\small youssef.ghallab@mbzuai.ac.ae}
}

\begin{document}
\maketitle
{\renewcommand{\thefootnote}{\fnsymbol{footnote}}
\footnotetext[2]{Equal contribution.}}
\begin{abstract}
Vision-language-action models can perform diverse manipulation tasks but tend to forget previously learned skills when learning new behaviors. World-action models can rehearse these skills by generating observations and actions, but prediction errors accumulate over full-episode rollouts, degrading replay and introducing errors in task learning. We introduce {\bfseries STAGE-WAM}, a hierarchical generative replay method that exploits the local structure of policy and world-model training. Given a task instruction and a stage description, the model synthesizes an anchor comprising multi-view images and the robot’s proprioceptive state. A frozen copy of the model generates short rollouts from these anchors, allowing replay to start at any task stage without first generating the preceding trajectory. Only task instructions and stage descriptions are retained from earlier tasks. The updated model trains on these rollouts alongside new demonstrations, prioritizing stages where its action predictions diverge most from those of the frozen model. Across all four LIBERO suites, STAGE-WAM reduces forgetting relative to full-episode replay under the same training budget while achieving comparable success on new tasks. Our experiments demonstrate a significant increase in success rates for previously learned tasks, from 8.9\% to 70.4\% on LIBERO-Long and from 71.8\% to 93.6\% on LIBERO-Object, respectively. Experiments with a Franka robot arm confirm the transfer of these results to real-world tasks. Code and models are available at \texttt{\url{https://youssef-ghallab.github.io/STAGE-WAM/}}.

\end{abstract}

\section{Introduction}
\label{sec:intro}

\begin{figure}[t]
\centering
\includegraphics[width=\columnwidth]{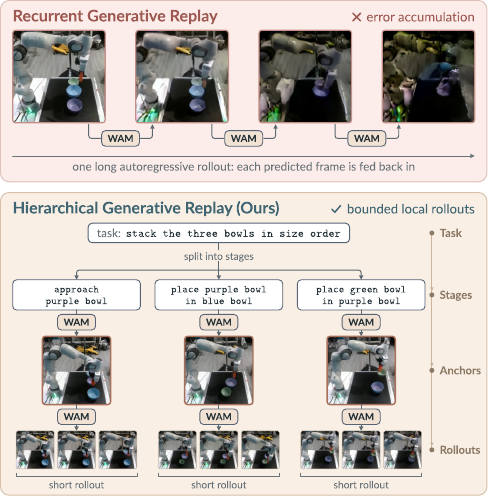}
\caption{\textbf{Hierarchical generative replay prevents error accumulation on long-horizon tasks.}
\textit{Top:} Recurrent generative replay (REGEN~\cite{govind2026world}) recursively feeds each predicted frame back into the world action model, causing errors to compound and the replayed scene to degrade over time.
\textit{Bottom:} The proposed hierarchical generative replay decomposes the task into stages, generates an anchor frame for each stage, and performs short local rollouts initialized from these anchors. As each rollout is short and starts from a fresh anchor, errors remain bounded and the replayed demonstrations retain high fidelity.}
\vspace{-.3cm}
\label{fig:teaser}
\end{figure}

Language-conditioned robotic policies map sensory observations and task instructions to motor actions. Such policies, learned from demonstrations, have shown success across diverse manipulation tasks~\cite{zhao2023learning,chi2025diffusion,zitkovich2023rt,kim2024openvla,black2024pi_0}. Deployed robots, however, must also acquire new tasks sequentially without losing previous skills. Fine-tuning on new demonstrations can cause catastrophic forgetting, degrading performance on previously learned tasks~\cite{wang2024comprehensive,kirkpatrick2017overcoming,liu2023libero}. Replaying previous demonstrations offers a direct remedy, but in practice, retaining them may be constrained by privacy, storage, or licensing requirements.

In this work, we study continual learning without retaining real observations or demonstrations from previous tasks. Two common approaches to learning without previous data are regularization and generative replay. Regularization protects parameters important to previous tasks~\cite{kirkpatrick2017overcoming}, but trades adaptability to new tasks against retention of previous skills. Generative replay instead synthesizes previous training samples~\cite{shin2017continual,van2020brain}. For robot policies, this requires generating observations paired with appropriate actions while preserving the generator itself across task updates. World-Action Models (WAMs) provide a shared architecture for policy learning and replay generation. Cosmos Policy~\cite{kim2026cosmos}, for example, jointly models actions and future observations using a pretrained video diffusion model. Depending on its conditioning, the same network predicts either an action chunk---a short sequence of future actions---from the current observation and instruction, or future observations conditioned on actions. This enables self-generated replay without a separate generative network, while still maintaining the model's generative capabilities.

This paradigm was recently instantiated in REGEN~\cite{govind2026world}, where a frozen teacher trained on previous tasks generates complete replay episodes, which are then combined with new demonstrations to train the student. While REGEN shows initial success, its design has two limitations. First, each replay episode is rolled out autoregressively from a fixed initial state over the full task horizon, so prediction errors compound with every step, degrading visual quality and action--observation consistency. This degradation is most severe in the later \emph{stages} of a task (see Figure~\ref{fig:teaser}, \emph{Top}).  Second, replay is allocated uniformly across tasks and stages, although some tasks and stages are forgotten considerably more than others.

We observe that the policy and world-model training objectives do not require complete generated episodes; rather, they operate on local windows, each comprising an observation, an action chunk, and the subsequent observation. Consequently, replay may be generated as short local windows distributed across all stages of a task, rather than as full rollouts originating from the initial state. The principal challenge, therefore, is to obtain an observation that initializes a window at an arbitrary task stage without retaining previous observations or demonstrations.
To address this challenge, we explore \emph{hierarchical generative replay} and propose \textbf{STAGE-WAM} (see Figure~\ref{fig:teaser}, \emph{Bottom}). Our method divides tasks into stages and generates a starting observation for each stage, termed an \emph{anchor}. Starting from an anchor, STAGE-WAM then generates short, fixed-length rollouts, thereby preventing the error accumulation typical of long rollouts. To account for the uneven distribution of forgetting, we further propose \emph{disagreement-guided resampling}, which allocates replay to more challenging stages. 

We evaluate STAGE-WAM on four LIBERO~\cite{liu2023libero} suites and on a physical Franka robot. Without storing any data from previously learned tasks, STAGE-WAM significantly outperforms state-of-the-art methods in success rates for previously learned tasks while preserving the ability to learn new tasks. We show the benefits of both hierarchical generative replay and disagreement-guided resampling. We also demonstrate the transfer of our method to the real robot, where STAGE-WAM retains previously learned real-world tasks. In summary, we make the following contributions:

\begin{itemize}[--]
\item \textbf{Hierarchical generative replay}.
STAGE-WAM generates anchors from text to replay any task stage with a short rollout, without storing past demonstrations or generating full episodes (\Cref{sec:stage_conditioned_replay_generation}).
\item \textbf{Disagreement-guided resampling}.
We prioritize replay for task–stage pairs where the student’s action predictions diverge most from the teacher’s (\Cref{sec:disagreement_guided_resampling}).
\item \textbf{Continual learning in simulation and on a real robot}.
Across all four LIBERO suites and on a Franka arm, STAGE-WAM significantly reduces forgetting compared to the state of the art while preserving success on new tasks.
\end{itemize}

\section{Related Work}
\label{sec:related}

\paragraph{Continual Robot Learning.}
Continual robot learning seeks to acquire new behaviors while retaining previous skills, as benchmarked by LIBERO~\cite{liu2023libero}. Existing approaches rely on parameter regularization~\cite{kirkpatrick2017overcoming}, skill discovery and retrieval~\cite{wan2024lotus,lee2024incremental}, task-specific adapters~\cite{liu2024tail}, or multimodal distillation~\cite{roy2025m2distill}; for vision-language-action models, CLARE~\cite{romer2026clare} expands and routes adapters, while Stellar VLA~\cite{wu2025continually} maintains an evolving skill-knowledge space with a small replay buffer. In contrast, our approach uses the world-action model itself to generate rehearsal data, without retaining demonstrations of previous tasks.
\vspace{-1em}
\paragraph{Generative Replay and Replay Selection.}
Generative replay trains a learner on synthetic samples from previous tasks alongside new data~\cite{shin2017continual}. For robots, CRIL~\cite{gao2021cril} synthesizes trajectories with a generative adversarial network and a dynamics-aware predictor, while t-DGR~\cite{yue2024t} generates states conditioned on trajectory timesteps and labels them with the previous policy, avoiding autoregressive error accumulation. Our method instead generates replay from text-conditioned \emph{stage anchors} within a single WAM. For replay selection, maximally interfered retrieval prioritizes samples vulnerable to model updates~\cite{aljundi2019online}, whereas our resampling targets task--stage pairs by teacher--student disagreement.
\vspace{-1em}
\paragraph{World-Action Models and Synthetic Rehearsal.}
Joint video--action models unify observation prediction and action generation~\cite{guo2024prediction,zhu2025unified}. Cosmos Policy~\cite{kim2026cosmos} implements these capabilities through a shared video diffusion backbone. REGEN~\cite{govind2026world} exploits this capability for continual learning by recurrently generating full replay episodes from previous-task instructions and current-task observations, and suffers from visual degradation and action--observation inconsistency over extended rollouts. R$^2$-WAM~\cite{fang2026data} further improves generated replay through completion-aware truncation and physical-consistency filtering. In contrast, we avoid extended rollouts altogether: the WAM generates anchors at specified task stages and replays only short continuations from each anchor, thereby bounding the autoregressive depth.

\section{Method}
\label{sec:method}
\label{sec:overview}

A world-action model deployed across a sequence of tasks must retain knowledge of previous tasks while learning new ones, with only the model itself and the task text as memory for each previous task. To achieve this, our method builds on the observation that the policy and world-model objectives decompose into local windows, each comprising an observation, an action chunk, and the subsequent observation; replay therefore requires reliable windows at every stage of every previous task rather than complete episodes. Stage-conditioned replay comprises two components. First, the model learns to generate \emph{anchors}, observations of a task at a specified stage, from text alone (\Cref{sec:anchor_generation}), and a frozen copy of the previous model extends each anchor into a short rollout (\Cref{sec:teacher_rollouts}) on which the student is trained alongside the new task (\Cref{sec:replay_training}). Second, disagreement-guided resampling reallocates replay toward the task--stage pairs where teacher and student diverge most (\Cref{sec:disagreement_guided_resampling}).

\subsection{Preliminaries}
\label{sec:prelim}

\noindent \textbf{Continual Learning.}
We start with a pretrained base policy $\theta_0$, trained on observation--action demonstrations $\mathcal{D}_0$ from a set of base tasks $\mathcal{T}_0$. Our goal is to adapt this policy to new tasks indexed by $n\in\{1,\ldots,N\}$ as they arrive sequentially, while retaining its ability to perform previously learned tasks. Each task $i$ has a natural-language instruction $\ell_i$ and consists of $M$ \emph{stages} describing successive phases of its execution, with a short text description $s_{i,m}$ for each stage $m\in\{1,\ldots,M\}$. For the \emph{current task} $n$, the policy receives demonstrations $\mathcal{D}_n$. The previous tasks are $\mathcal{T}_{<n}=\mathcal{T}_0\cup\{1,\ldots,n-1\}$, where base-task indices are distinct from new-task indices. For these previous tasks, a \emph{continual cache} $\mathcal{C}_{<n}$ stores only their instructions and stage descriptions, indexed by \emph{task--stage pairs} $(i,m)$ with $i\in\mathcal{T}_{<n}$. Only $\mathcal{D}_n$ is available as the real demonstration data; no observations, images, or simulator states from previous tasks are accessible. We initialize the policy $\theta_n$ from $\theta_{n-1}$ and retain a frozen copy $\bar\theta=\theta_{n-1}$. We refer to $\bar\theta$ and $\theta_n$ as the \emph{teacher} and \emph{student}, respectively. The teacher uses $\mathcal{C}_{<n}$ to generate synthetic replay data for previous tasks online, on which the student is trained together with $\mathcal{D}_n$; the construction of this replay is detailed in \Cref{sec:stage_conditioned_replay_generation}. At inference, the current model acts purely as a policy: given an observation $\vo_t$ and an instruction $\ell_i$, it predicts an action chunk $\vA_t$ for the robot to execute; no replay, teacher, or \emph{anchor} generation is involved. \vspace{1em}

\noindent \textbf{World Action Model.}
A world-action model (WAM) is a single network that learns both a policy, which predicts actions from the current observation and a task instruction, and a world model \cite{wang2026unified,zhu2025unified,kim2026cosmos}, which predicts how observations evolve in response to those actions. We consider a robot arm with a parallel-jaw gripper, observed by a fixed external camera and a wrist-mounted camera. An observation $\vo_t=(\xag_t,\xwr_t,\vq_t)$ consists of the RGB images $\xag_t$ and $\xwr_t$ from the external and wrist cameras, respectively, and a proprioceptive state $\vq_t\in\mathbb{R}^{d_{\text{prop}}}$. Actions are predicted as chunks \cite{kim2026cosmos} $\vA_t=(\va_t,\ldots,\va_{t+H-1})$, with $\va_t\in\mathbb{R}^{d_{\text{act}}}$, and the robot executes each chunk in full before the model is queried again. Each demonstration is a temporally ordered sequence of $T$ observation--action pairs, $\tau=\{(\vo_{t},\va_{t})\}_{t=1}^{T}$, where $T$ denotes the number of time steps in the episode. At any time step $t$ of an episode, a training sample takes the form $(\vo_{t},\vA_{t},\vo_{t+H})$, comprising an observation $\vo_t$, the action chunk $\vA_t$ grouping the next $H$ actions, and the observation $\vo_{t+H}$ reached after executing that chunk. Given a task instruction $\ell_i$, the \textit{policy mode} $p_\theta(\vA_t,\vo_{t+H}\mid\vo_t,\ell_i)$ jointly predicts the action chunk and the observation that follows it, and the \textit{world mode} $p_\theta(\vo_{t+H}\mid\vo_t,\vA_t,\ell_i)$ predicts the next observation given a chunk; both share the parameters $\theta$. We instantiate the WAM with Cosmos Policy \cite{kim2026cosmos}, a latent video diffusion model \cite{agarwal2025cosmos} that encodes multi-view observations, proprioception, and actions into a shared latent sequence conditioned on the task instruction. By varying which latent frames are provided as input, a single denoiser realizes both the policy and world-model distributions.

\begin{figure*}[t]
\centering
\includegraphics[width=\textwidth]{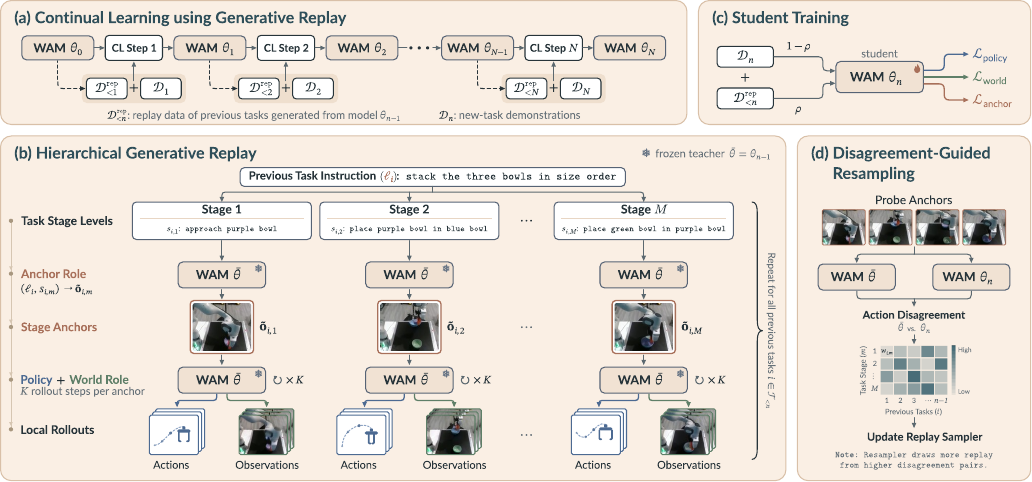}
\caption{\textbf{STAGE-WAM: hierarchical generative replay.}
\textbf{(a)} Continual learning with generative replay: at each continual step $n$, the model $\theta_n$ is trained on new-task demonstrations $\mathcal{D}_n$ together with replay data $\mathcal{D}^{\mathrm{rep}}_{<n}$ of previous tasks, generated by the previous model $\theta_{n-1}$.
\textbf{(b)} Replay generation by the frozen teacher $\bar\theta=\theta_{n-1}$. For each previous task $i\in\mathcal{T}_{<n}$, the task instruction $\ell_i$ is decomposed into stage-level instructions $s_{i,1},\dots,s_{i,M}$. For every stage $m$, the \emph{anchor} role, which we introduce, generates a stage anchor $\tilde\vo_{i,m}$ from $(\ell_i, s_{i,m})$; the \emph{policy} and \emph{world} roles then extend each anchor into a local rollout of $K$ steps, producing actions and observations. Repeating (b) for all previous tasks yields the replay set $\mathcal{D}^{\mathrm{rep}}_{<n}$.
\textbf{(c)} The student $\theta_n$ is trained on $\mathcal{D}_n$ and $\mathcal{D}^{\mathrm{rep}}_{<n}$, mixed in proportions $1-\rho$ and $\rho$, under the policy, world, and anchor losses $\mathcal{L}_{\mathrm{policy}}$, $\mathcal{L}_{\mathrm{world}}$, and $\mathcal{L}_{\mathrm{anchor}}$.
\textbf{(d)} Disagreement-guided resampling compares the actions of the teacher $\bar\theta$ and the student $\theta_n$ on probe anchors to form a disagreement matrix $\Omega_n$ over task--stage pairs. It then updates the replay sampler to draw more replay from higher-disagreement pairs.}
\label{fig:pipeline}
\end{figure*}


\subsection{Hierarchical Replay Generation}
\label{sec:stage_conditioned_replay_generation}

\begin{figure*}[t]
\centering
\includegraphics[width=1.0\textwidth]{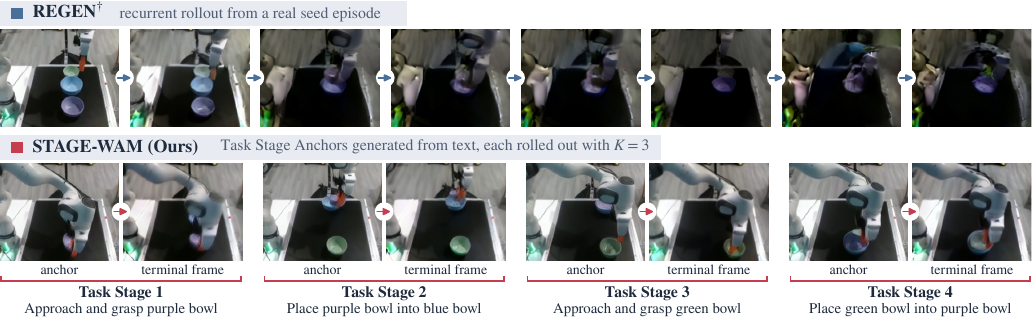}
\caption{\textbf{Replay Quality: REGEN$^{\dagger}$ vs.\ STAGE-WAM on the real-robot bowl-stacking task.} (\textit{Top}) REGEN$^{\dagger}$ rolls out recurrently from a real seed episode, and visual fidelity degrades as errors compound. (\textit{Bottom}) STAGE-WAM generates a stage-consistent anchor from text for each task stage and extends it with a short rollout, preventing error accumulation.}
\label{fig:rollout_degradation}
\end{figure*}

When learning the \emph{current task} $n$, the \emph{student} must rehearse the \emph{previous tasks} in $\mathcal{T}_{<n}$, yet the continual cache $\mathcal{C}_{<n}$ retains only their instructions and stage descriptions. All replay must therefore be generated by the \emph{teacher}. REGEN \cite{govind2026world} addresses this by rolling out the teacher from an initial state, pairing the current task’s scene with an earlier task’s instruction, to generate complete replay episodes. Such rollouts, however, suffer from compounding prediction errors, resulting in progressively degraded fidelity at later task stages (see \Cref{fig:rollout_degradation}). We observe that complete episodes are not required by the training objective: both distributions of the WAM condition on a single observation and predict at most one chunk ahead, so their training objectives decompose into sums over local windows. We therefore define the basic replay unit as a local transition
\begin{equation}
r_t=(\ell_i,\,\vo_t,\,\vA_t,\,\vo_{t+H}),
\label{eq:replay_unit}
\end{equation}
where, for a previous task $i\in\mathcal{T}_{<n}$ with instruction $\ell_i$, $\vo_t$ is the observation at time step $t$, $\vA_t$ is an action chunk predicted by the teacher, and $\vo_{t+H}$ is the teacher's prediction of the observation that follows. Constructing local windows from $r_t$ requires neither a terminal reward nor a complete episode. It does, however, require two components that are unavailable from the continual cache alone: (i) starting observations, which we term \emph{anchors}, that cover every stage of each previous task, and (ii) actions and successor observations consistent with these \emph{anchors}. To provide the first, we introduce an \emph{anchor} role that generates \emph{anchors} from the cached instructions and stage descriptions (\Cref{sec:anchor_generation}); short teacher rollouts (\Cref{sec:teacher_rollouts}) provide the second.

\subsubsection{Anchor Generation}
\label{sec:anchor_generation}

Generating \emph{anchors} from the continual cache requires a model capable of generating observations from text alone. Rather than introducing an external generator, we extend the same WAM with a third role, the \emph{anchor} role, which generates a full observation $\vo$, comprising agent- and wrist-camera images together with proprioceptive state, conditioned solely on a task instruction $\ell$ and a stage description $s$. This role models the distribution $p_\theta(\vo\,|\,\ell,s)$. Since \emph{anchor} generation must remain available for all previous tasks throughout continual learning, this role is itself subject to continual learning: it is trained on real demonstrations when available and retained for previous tasks through rehearsal. \vspace{0.5em}

\noindent \textbf{Training the Anchor Role.}
For the current task $n$, the student $\theta_n$ learns the \emph{anchor} role from observations in $\mathcal{D}_n$ paired with the task instruction $\ell_n$ and stage labels. Before training, a vision-language model (VLM) processes the demonstration frames from both camera views $(\xag,\xwr)$, together with $\ell_n$ and the $M$ stage descriptions $\{s_{n,m}\}_{m=1}^M$, and assigns each observation a stage label $m\in\{1,\ldots,M\}$ ; details are provided in appendix~(\Cref{app:anchor_details}). Conditioned on $\ell_n$ and the assigned stage description $s_{n,m}$, the \emph{anchor} role learns to reconstruct the corresponding observation\footnote{Observation contains both camera views and robot proprioception.} with the denoising loss
\begin{equation}
\mathcal{L}_{\mathrm{anc}} = e_q + e_{\mathrm{wrist}} + e_{\mathrm{agent}},
\label{eq:anc_loss}
\end{equation}
where $e_q$, $e_{\mathrm{wrist}}$, and $e_{\mathrm{agent}}$ denote the denoising errors on the proprioception, wrist-view, and agent-view latent frames, respectively. The student learns this role jointly with the policy and world-model roles, while rehearsing \emph{anchor} generation for previous tasks in $\mathcal{T}_{<n}$ using teacher-generated targets (\Cref{sec:replay_training}). No real demonstrations from previous tasks are accessed. The same labeling and joint training procedure is also applied during base training on $\mathcal{D}_0$ and when learning each previous task $i\in\{1,\ldots,n-1\}$ on $\mathcal{D}_i$; rehearsal is included when learning each task after base training. Learning the \emph{anchor} role for the current task $n$ enables replay of this task when learning the subsequent task $n+1$. At that point, $\theta_n$ becomes the frozen teacher and generates \emph{anchors} for task $n$ from its cached instruction and stage descriptions, without accessing $\mathcal{D}_n$. Continual learning of the \emph{anchor} role therefore enables replay for each newly learned task while preserving the ability to generate \emph{anchors} for previous tasks. \vspace{0.5em}

\noindent \textbf{Sampling Anchors for Replay.}
When learning the current task $n$, we use the \emph{anchor} role learned and retained in $\theta_{n-1}$ to generate starting observations for the replay of previous tasks. At the start of training, the frozen teacher $\bar\theta=\theta_{n-1}$ samples an \emph{anchor} for each task--stage pair $(i,m)$ present in the continual cache $\mathcal{C}_{<n}$:
\begin{equation}
\tilde\vo_{i,m}\sim p_{\bar\theta}(\vo\mid\ell_i,s_{i,m}),
\label{eq:anchor_sample}
\end{equation}
conditioning solely on the cached instruction and stage description. Each \emph{anchor} is a synthetic observation at stage $m$ of a previous task $i\in\mathcal{T}_{<n}$, and together with its conditioning forms the tuple $(\ell_i,\,s_{i,m},\,\tilde\vo_{i,m})$, which serves both as the starting point of a replay rollout (\Cref{sec:teacher_rollouts}) and as a training example for rehearsing the anchor role. The shared model thus serves as its own generative memory, supplying replay starting points without stored observations.

\subsubsection{Anchor-Conditioned Teacher Rollouts}
\label{sec:teacher_rollouts}
An \emph{anchor} provides a starting observation for a previous task, but does not specify the action to take or the resulting observation. Before training the student $\theta_n$ on the current task $n$, the frozen teacher $\bar\theta=\theta_{n-1}$ extends each sampled \emph{anchor} $(\tilde\vo)$ into a short rollout to produce replay units, without accessing real demonstrations from previous tasks. Starting from an \emph{anchor} $\tilde\vo$ for task $i\in\mathcal{T}_{<n}$, the teacher alternates between its policy and world-model roles. The \emph{policy} role samples\footnote{The policy role jointly predicts actions and future observations; we retain only the action chunk and discard its observation prediction.} an action chunk $\tilde\vA\sim p_{\bar\theta}(\vA\mid\tilde\vo,\ell_i)$, and the \emph{world} role predicts the successor observation $\tilde\vo'\sim p_{\bar\theta}(\vo'\mid\tilde\vo,\tilde\vA,\ell_i)$, explicitly conditioning on the sampled action chunk. The predicted observation $\tilde\vo'$ becomes the input to the next rollout step. This alternation repeats for $K$ steps, yielding replay units indexed by $k\in\{0,\ldots,K-1\}$:
\begin{equation}
r_k=(\ell_i,\,\tilde\vo_{kH},\,\tilde\vA_{kH},\,\tilde\vo_{(k+1)H}),
\label{eq:rollout}
\end{equation}
where $\tilde\vo_0$ is the sampled anchor. After $K$ steps, the rollout terminates, and the teacher starts a new rollout from the next anchor. We collect the replay units generated from all anchors for a task--stage pair $(i,m)$ into $\mathcal{D}^{\mathrm{rep}}_{i,m}$. The full replay set used when learning the current task $n$ is
\begin{equation}
\mathcal{D}^{\mathrm{rep}}_{{<}n}=\bigcup_{i\in\mathcal{T}_{<n}}\bigcup_{m=1}^{M}\mathcal{D}^{\mathrm{rep}}_{i,m}.
\end{equation}
Bounding each rollout to $K$ steps limits the accumulation of prediction errors caused by autoregressive feedback, including when replay begins at a late stage of a long task. Replay fidelity also depends on the anchor itself, which determines the starting observation from which the rollout proceeds.

\subsection{Continual Learning Objective}
\label{sec:replay_training}
\label{sec:objective}

For the current task $n$, the student $\theta_n$, initialized from $\theta_{n-1}$, is trained on $\mathcal{D}_n$ together with the teacher-generated replay $\mathcal{D}^{\mathrm{rep}}_{<n}$ for all previous tasks $\mathcal{T}_{<n}$. \vspace{1em}

\noindent \textbf{Data Composition.}
At any continual step $n$, a fraction $\rho$ of each training batch is drawn from the generated replay set $\mathcal{D}^{\mathrm{rep}}_{<n}$, initially sampled uniformly over task--stage pairs represented in \emph{continual cache} $\mathcal{C}_{<n}$; the remainder comes from $\mathcal{D}_n$. Each source is split equally among the \textit{policy}, \textit{world}, and \textit{anchor} roles. The two sources differ in their targets: examples from $\mathcal{D}_n$ carry ground-truth observations and actions for the current task, while those in $\mathcal{D}^{\mathrm{rep}}_{<n}$ are synthesized by the teacher for the previous tasks. \Cref{sec:disagreement_guided_resampling} describes how the allocation over pairs is subsequently updated based on measured teacher-student policy drift.

\vspace{0.5em}    
\noindent \textbf{Training Objective.}
Let $e_{\mathrm{act}}$ denote the denoising error on the action latent frame, and $e_q$, $e_{\mathrm{wrist}}$, and $e_{\mathrm{agent}}$ those on the proprioception, wrist-view, and agent-view latent frames of the predicted observation. The per-role losses are
\begin{equation}
\mathcal{L}_{\mathrm{pol}}=e_{\mathrm{act}}+e_q+e_{\mathrm{wrist}}+e_{\mathrm{agent}},
\label{eq:policy_loss}
\end{equation}
\begin{equation}
\mathcal{L}_{\mathrm{wld}}=e_q+e_{\mathrm{wrist}}+e_{\mathrm{agent}},
\label{eq:world_loss}
\end{equation}
with $\mathcal{L}_{\mathrm{anc}}$ defined in \Cref{eq:anc_loss}. Although $\mathcal{L}_{\mathrm{wld}}$ and $\mathcal{L}_{\mathrm{anc}}$ have the same form, their conditioning differs: the world-model role conditions on $(\vo,\vA,\ell)$, whereas the anchor role conditions solely on $(\ell,s)$. All three roles are jointly optimized with equal weight:
\begin{equation}
\mathcal{L}_{\mathrm{wam}}=\tfrac13\big(\mathcal{L}_{\mathrm{pol}}+\mathcal{L}_{\mathrm{wld}}+\mathcal{L}_{\mathrm{anc}}\big).
\label{eq:wam_loss}
\end{equation}
The same objective applies to both data sources:
\begin{equation}
\mathcal{L}(\theta_n)=(1-\rho)\,\mathbb{E}_{\mathcal{D}_n}[\mathcal{L}_{\mathrm{wam}}]+\rho\,\mathbb{E}_{\mathcal{D}^{\mathrm{rep}}_{<n}}[\mathcal{L}_{\mathrm{wam}}],
\label{eq:objective}
\end{equation}
where $\rho$ remains fixed throughout training. After training, $\mathcal{D}_n$ is discarded, and the current task's instruction $\ell_n$ and stage descriptions $\{s_{n,m}\}_{m=1}^{M}$ are added to the \emph{continual cache} for learning task $n+1$.

\subsection{Disagreement-Guided Resampling}
\label{sec:disagreement_guided_resampling}

When the student adapts to a new task, the resulting forgetting is not distributed uniformly: it tends to concentrate on a few previous task--stage pairs, while others are largely unaffected. Uniform replay allocates the same budget to all pairs and therefore under-serves precisely those most vulnerable to forgetting. Identifying and up-weighting these pairs is desirable, yet forgetting cannot be measured directly in the absence of stored data. We therefore introduce a proxy, a \emph{disagreement matrix} ${\Omega}_n=[\omega_{i,m}]$ whose entry $\omega_{i,m}$ quantifies, for each task--stage pair $(i,m)\in\mathcal{C}_{<n}$, how far the student's policy has drifted from the teacher's, and use it to steer replay toward the most affected pairs. Accordingly, training of student $(\theta_n)$ is split into two rounds: the first proceeds under uniform sampling from the replay data $\mathcal{D}^{\mathrm{rep}}_{<n}$, and the second draws more replay from higher disagreement pairs.

To construct the matrix, the teacher generates \emph{probe anchors} for every task--stage pair, independently of the anchors used to construct the original replay data $\mathcal{D}^{\mathrm{rep}}_{<n}$. On each probe anchor, teacher and student denoise from the same initial noise, and their action predictions are compared along the denoising trajectory; pairs on which the two models disagree more have drifted further. To ensure this comparison is comparable across pairs, each pair's disagreement is normalized by the teacher's sampling variability, estimated from two independent teacher runs on the same anchor. The normalized scores serve as a proxy for forgetting: greater disagreement indicates a greater expected benefit from additional rehearsal, though they are not error estimates. In the second round, the resampler draws replay with probability proportional to each pair's score, mixed with a uniform floor that guarantees every pair a minimum sampling rate. These probabilities are computed once and held fixed for the round, and require neither stored data from previous tasks nor simulator success labels. Further details about the disagreement-guided resampling can be found in appendix (\Cref{app:disagreement_guided_resampling}).

\section{Experiments and Results}
\label{sec:experiments}

\begin{table*}[t]
\caption{\textbf{Comparison of STAGE-WAM with Baselines on the four LIBERO Suites.} Results are averaged over ten tasks (six base tasks, then four continual tasks). ER \cite{rolnick2019experience} stores 10 real demonstrations per previous task. REGEN \cite{govind2026world} row reports the authors' published results (-- means not reported). REGEN$^{\dagger}$, reproduction under the same training budget as ours, initializes rollouts from stored real frames; ER and REGEN$^{\dagger}$ are thus privileged references. Bold marks the best result without access to previous-task data.}
\label{tab:main}
\centering
\small
\setlength{\tabcolsep}{6pt}
\resizebox{1.0\textwidth}{!}{%
\begin{tabular}{@{}l|ccc|ccc|ccc|ccc@{}}
\toprule
 & \multicolumn{3}{c}{\textsc{LIBERO}-\textsc{Spatial}} & \multicolumn{3}{c}{\textsc{LIBERO}-\textsc{Object}} & \multicolumn{3}{c}{\textsc{LIBERO}-\textsc{Goal}} & \multicolumn{3}{c}{\textsc{LIBERO}-\textsc{Long}} \\
\cmidrule(lr){2-4}\cmidrule(lr){5-7}\cmidrule(lr){8-10}\cmidrule(l){11-13}
\textsc{Method} & \textsc{FWT}\metricup & \textsc{NBT}\metricdown & \textsc{AUC}\metricup & \textsc{FWT}\metricup & \textsc{NBT}\metricdown & \textsc{AUC}\metricup & \textsc{FWT}\metricup & \textsc{NBT}\metricdown & \textsc{AUC}\metricup & \textsc{FWT}\metricup & \textsc{NBT}\metricdown & \textsc{AUC}\metricup \\
\midrule
\multicolumn{13}{@{}l}{\texttt{Privileged Reference}} \\
\textsc{Experience Replay (ER)} & 92.1 & 2.60 & 90.4 & 98.2 & 0.50 & 97.9 & 93.6 & 4.90 & 90.7 & 87.4 & 2.70 & 85.4 \\
\textsc{REGEN$^{\dagger}$} & 92.0 & 27.4 & 72.8 & {98.8} & 22.8 & 83.0 & 94.0 & 56.7 & 54.9 & 86.6 & 66.5 & 41.2 \\
\midrule
\multicolumn{13}{@{}l}{\texttt{Without Access to Previous Tasks Data}} \\
\textsc{SFT} & \textbf{92.3 }& 70.3 & 44.9 & 97.8 & 79.9 & 44.6 & \textbf{94.2} & 90.4 & 33.9 & \textbf{88.4} & 85.5 & 30.2\\
\textsc{EWC} & 91.8 & 54.1 & 55.4 & 95.6 & 72.3 & 47.7 & 93.0 & 85.7 & 36.0 & 87.8 & 77.1 & 35.3 \\
\textsc{REGEN}  & 87.2 & 17.6 & 76.9 & 95.3 & 26.1 & 65.5 & 90.6 & 44.9 & 40.8 & -- & -- & -- \\
\oursrow \textsc{STAGE-WAM} (ours) & 92.0 & \textbf{7.00} & \textbf{87.0} & \textbf{98.0} & \textbf{4.70} & \textbf{94.7} & 93.4 & \textbf{9.70} & \textbf{86.7} & 87.2 & \textbf{6.90} & \textbf{82.0} \\
\bottomrule
\end{tabular}}
\end{table*}

\begin{figure*}[t]
\centering
\includegraphics[width=1.0\textwidth]{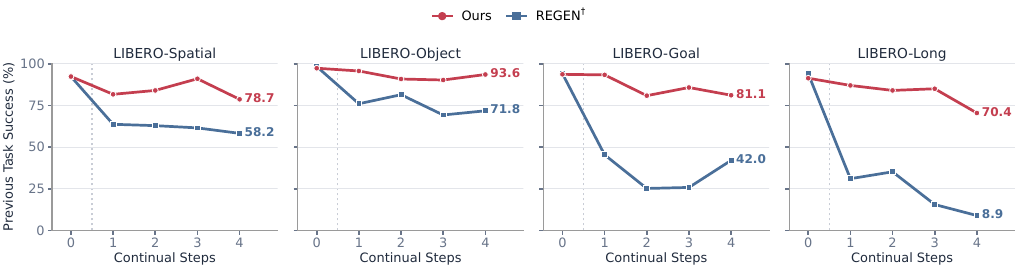}
\caption{\textbf{Success Rate of Previously Learned Tasks across Continual Steps.} Step~0 reports the average success rate of the base tasks on the base model $\theta_0$. At each continual step $n$, we report the average success rate of all tasks learned before step $n$ on the updated model $\theta_n$.}
\label{fig:forgetting}
\end{figure*}

\subsection{Experimental Setup}
\label{sec:protocol}
\noindent \textbf{Benchmarks and Task Sequences.}
We evaluate on all four \texttt{LIBERO} suites (Spatial, Object, Goal, and Long) \cite{liu2023libero}, each suite consists of ten language-conditioned manipulation tasks that test different forms of transfer: LIBERO-Spatial changes object positions while keeping the objects and goal fixed, LIBERO-Object swaps the object to manipulate while keeping the layout and goal fixed, LIBERO-Goal changes the task goal on the same objects and layout, and LIBERO-Long combines multi-step sub-goals with changing objects, positions, and layouts all at once. On each suite, tasks follow LIBERO’s standard order. Full task descriptions and orderings are provided in appendix (\Cref{app:benchmark_and_task_details}). The base model $\theta_0$ is first trained jointly on six base tasks, after which four tasks are added one per continual step, yielding models $\{\theta_1,\ldots,\theta_4\}$ each using only its own data. \vspace{1em}

\noindent \textbf{Baselines.}
We compare against three standard continual-learning baselines and a generative-replay method. \emph{Sequential Fine-Tuning} (SFT) naively updates the model parameters using only the data from the current task without any retention mechanisms. We include this approach as an experimental control to demonstrate the full extent of catastrophic forgetting, thereby establishing an empirical lower-bound reference. \emph{Elastic Weight Consolidation} (EWC) \cite{kirkpatrick2017overcoming} penalizes changes to parameters important for previous tasks via  regularization. \emph{Experience Replay} (ER) \cite{rolnick2019experience} stores a small number of real demonstrations per previous task and replays them during adaptation; as it accesses real previous-task data, it serves as a privileged reference rather than a directly comparable baseline. For generative replay, we compare against REGEN \cite{govind2026world}, which rolls out a frozen teacher to synthesize replay episodes for previous tasks. We report two variants: REGEN$^{\dagger}$, our reproduction under our training budget for a controlled comparison, and REGEN, the results reported by the authors under their original, substantially larger training budget. All baselines adopt the \texttt{Cosmos Policy} model \cite{kim2026cosmos}, built on the pretrained general-purpose video diffusion model \texttt{Cosmos-Predict2-2B-Video2World} \cite{nvidia2025cosmospredict2}; this backbone is pretrained for video generation and has never been trained on LIBERO or on robot actions, so all task knowledge is acquired from our training data (see \Cref{app:cosmos_policy} for details). Baseline configurations and further implementation details are provided in the appendix (\Cref{app:details_of_baseline_methods,app:implementation_details}). \\

\noindent \textbf{Evaluation Protocol and Metrics.}
After each continual step, we evaluate the resulting checkpoint on all tasks seen so far, running 50 episodes per task from LIBERO, with 5 action-denoising steps and 16 actions per query. We report three metrics adapted from LIBERO \cite{liu2023libero}: forward transfer (FWT), negative backward transfer (NBT), and area under the curve (AUC), all in \%. FWT measures the ability to acquire new tasks; NBT quantifies forgetting on previously learned tasks, and AUC measures overall performance across both current and previously learned tasks, capturing overall retention. Formal definitions and details are provided in the appendix (\Cref{app:evaluation_protocol_and_metrics}). We further evaluate our method on a \texttt{FRANKA} robot.

\subsection{Results and Discussion}

\noindent \textbf{Main Results.}
\Cref{tab:main} compares all methods on the four suites. Without replay, previous tasks are largely lost: SFT forgets most of what it has learned, and EWC \cite{kirkpatrick2017overcoming} recovers only a small fraction of this loss. All methods attain comparable FWT, indicating that replay does not impede learning of new tasks; they differ instead in retention. We include two \emph{privileged references} that access real previous-task data: ER \cite{rolnick2019experience}, which replays stored demonstrations, and REGEN$^{\dagger}$, a controlled variant of REGEN \cite{govind2026world} that initializes rollouts from stored real frames under the same training budget as STAGE-WAM. Without storing any previous-task data, STAGE-WAM forgets less than every method except ER, substantially less than REGEN$^{\dagger}$. \Cref{fig:forgetting} shows previous-task success across continual steps: REGEN$^{\dagger}$ loses much of its previous-task success at the first step and degrades further thereafter, whereas STAGE-WAM remains comparatively stable. The gap is largest on LIBERO-Long, whose tasks have the longest horizons, where after the final continual step REGEN$^{\dagger}$ retains 8.9\% success on previous tasks compared with 70.4\% for STAGE-WAM. We attribute this difference to the replay horizon: REGEN$^{\dagger}$ rehearses complete episodes, so the teacher's prediction errors compound over several rollout steps, whereas each STAGE-WAM rollout restarts from a freshly generated anchor after a few transitions. \vspace{1em}

\begin{table}[t]
\caption{\textbf{Ablation of STAGE-WAM components on LIBERO-Goal.} VLM: stage labels assigned by a vision-language model; without it, stages are defined by uniform stage bins. DGR: disagreement-guided resampling; without it, replay is sampled uniformly over task--stage pairs. Values are mean $\pm$ std over 3 evaluation seeds.}
\label{tab:ablation}
\centering
\small
\setlength{\tabcolsep}{4pt}
\newcommand{\up}[1]{\textcolor{green!50!black}{#1}}
\newcommand{\dn}[1]{\textcolor{red!70!black}{#1}}
\newcommand{\nc}[1]{\textcolor{gray}{#1}}
\newcommand{\cell}[3]{$#1\pm#2\,{}_{#3}$}
\newcommand{\cellb}[3]{$\mathbf{#1}\pm#2\,{}_{#3}$}
\resizebox{\columnwidth}{!}{%
\begin{tabular}{@{}llll@{}}
\toprule
\textsc{Method} & \textsc{FWT}\metricup & \textsc{NBT}\metricdown & \textsc{AUC}\metricup \\
\midrule
\textsc{SFT} (no replay)
& $\mathbf{94.6}\pm0.9$ & $90.8\pm1.2$ & $34.0\pm0.5$ \\
\textsc{REGEN}$^{\dagger}$ (full-episode replay)
& \cellb{94.6}{1.0}{}
& \cell{57.3}{1.5}{}
& \cell{55.3}{0.8}{} \\
\textsc{STAGE-WAM} \;(\xmark\,VLM, \xmark\,DGR)
& \cell{93.2}{1.1}{}
& \cell{14.4}{0.7}{}
& \cell{83.3}{0.9}{} \\
\textsc{STAGE-WAM} \;(\cmark\,VLM, \xmark\,DGR)
& \cell{94.0}{1.0}{}
& \cell{12.8}{1.3}{}
& \cell{85.2}{0.7}{} \\
\oursrow
\textsc{STAGE-WAM} \;(\cmark\,VLM, \cmark\,DGR)
& \cell{93.4}{1.1}{}
& \cellb{9.30}{1.3}{}
& \cellb{87.0}{0.8}{} \\
\bottomrule
\end{tabular}%
}
\vspace{-1.5em}
\end{table}

\begin{figure}[t]
\centering
\includegraphics[width=1.0\columnwidth]{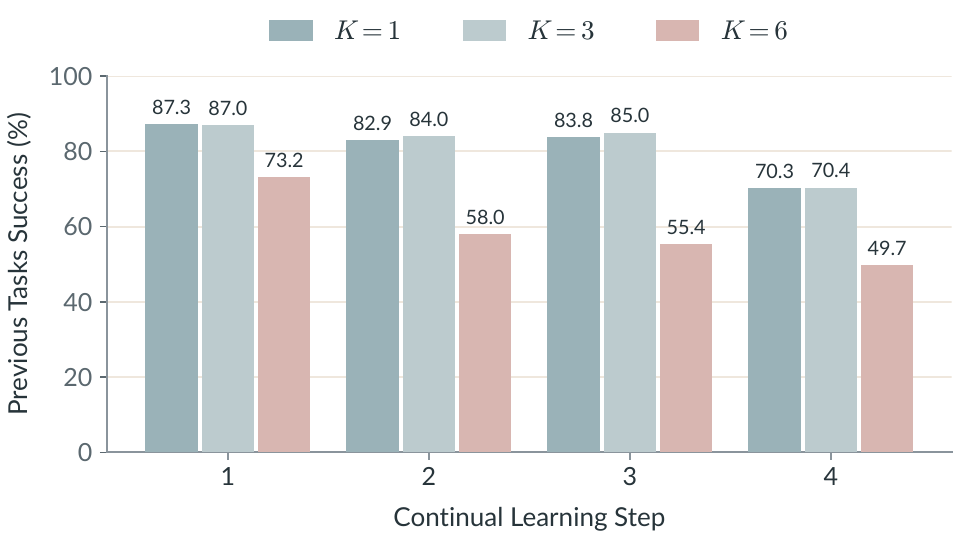}
\vspace{-2.0em}
\caption{Effect of rollout length $K$ on \textbf{LIBERO-Long}.}
\label{fig:rollout_length}
\end{figure}

\begin{figure}[t]
\centering
\includegraphics[width=1.0\columnwidth]{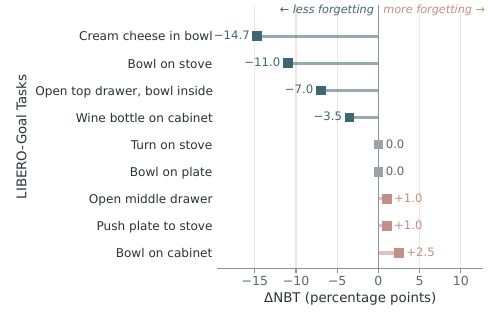}
\vspace{-1.5em}
\caption{\textbf{Disagreement-guided Resampling vs.\ Uniform Replay on LIBERO-Goal.} Each point is a task's NBT under disagreement-based resampling minus its NBT under uniform replay; negative values indicate less forgetting.}
\label{fig:goal_nbt_gap}
\end{figure}

\noindent \textbf{Ablation Studies and Analysis.}
\textit{Component Ablation:} On LIBERO-Goal (\Cref{tab:ablation}), each component reduces forgetting while leaving FWT essentially unchanged. Replacing full-episode replay with short rollouts from stage anchors accounts for the largest gain, reducing NBT by roughly a factor of four relative to REGEN$^{\dagger}$, indicating that stage-aligned anchors with a bounded rollout horizon account for most of the improvement. Assigning stage labels with a VLM rather than splitting each episode into equal-length segments yields a further, smaller reduction in forgetting, suggesting that semantically aligned stages provide better-placed anchors. Disagreement-guided resampling provides an additional gain on top of both, showing that concentrating replay on the most affected task--stage pairs further improves retention under a fixed replay budget. \textit{Rollout Length:} At a fixed replay budget, $K{=}1$ and $K{=}3$ yield comparable previous-task success on LIBERO-Long, whereas $K{=}6$ degrades it markedly (\Cref{fig:rollout_length}); we use $K{=}3$ throughout. \textit{Disagreement-Guided Resampling:} On LIBERO-Goal, resampling substantially reduces forgetting on a few tasks while leaving the remaining tasks nearly unchanged (\Cref{fig:goal_nbt_gap}), indicating that it concentrates replay where forgetting occurs. \vspace{1em}

\begin{figure}[t]
\centering
\includegraphics[width=1\columnwidth]{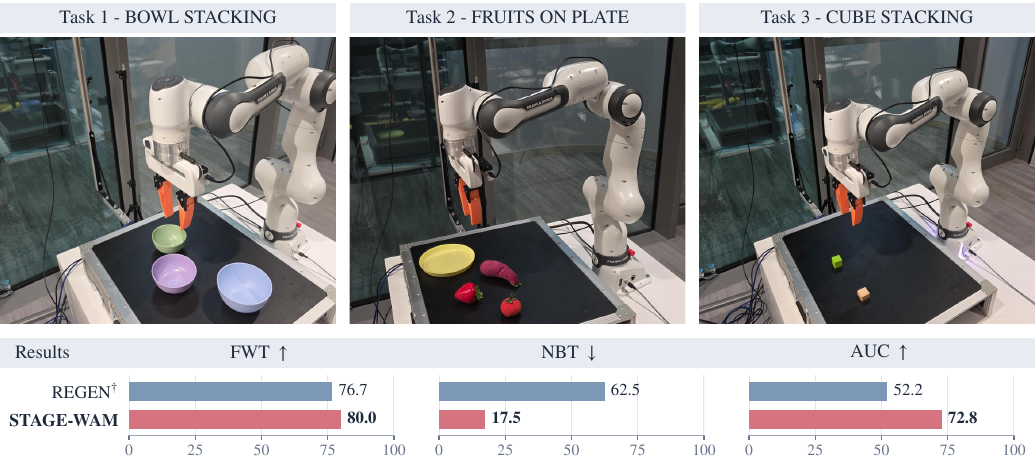 }
\caption{\textbf{Real-Robot Continual Learning on a FRANKA.} (\textit{top}) tasks in the order they are learned;  (\textit{bottom}) FWT, NBT, and AUC computed from 10 trials per task. STAGE-WAM matches REGEN$^{\dagger}$ in FWT while forgetting substantially less.\\
} 
\vspace{-1.5em}
\label{fig:real_robot}
\end{figure}

\noindent \textbf{Real-Robot Results.}
We repeat the comparison with REGEN$^{\dagger}$ on a FRANKA arm (\Cref{fig:real_robot}). The base model is trained on \texttt{bowl stacking}, and two continual steps then add \texttt{placing fruits on a plate} and \texttt{cube stacking}; after each step, every learned task is evaluated. Both methods acquire each new task comparably well, but REGEN$^{\dagger}$ almost entirely forgets bowl stacking once later tasks are added, whereas STAGE-WAM retains most of its performance. These results mirror those on LIBERO: comparable FWT, and substantially less forgetting without storing any previous-task data. Hardware, demonstrations, and training settings are detailed in appendix (\Cref{app:real_robot_results}).

\section{Conclusion}
\label{sec:conclusion}
We presented STAGE-WAM, a hierarchical generative replay framework for continual robot learning that requires no data from previous tasks. Its anchor role synthesizes observations at specified task stages from text, and short rollouts from each anchor let replay begin at any stage while limiting error accumulation; disagreement-guided resampling further concentrates replay on the most drifted task--stage pairs. Across all four LIBERO suites and a physical Franka robot, STAGE-WAM substantially reduces forgetting relative to generative replay at an equal budget, even when the baseline uses stored real frames, while learning new tasks equally well. These results suggest that a world-action model can serve as its own generative memory where retaining demonstrations is constrained.

\section*{Acknowledgments}
This work was in part supported by the Institute of Information \& Communications Technology Planning \& Evaluation (IITP) grant funded by the Korean government (MSIT) (\# RS-2024-00457882, National AI Research Lab Project).

\vspace{0.5cm}

\markpos{endoftext}
{
    \small
    \bibliographystyle{ieeenat_fullname}
    \bibliography{main}
}


\clearpage
\setcounter{page}{1}
\maketitlesupplementary
\appendix
\renewcommand\thesection{\Alph{section}} 
\renewcommand\thetable{\Alph{table}}     
\renewcommand\thefigure{\Alph{figure}}   
\counterwithin{equation}{section}

\setcounter{section}{0}
\setcounter{table}{0}
\setcounter{figure}{0}
\setcounter{footnote}{0}

\noindent This supplementary material provides additional details on the benchmark, model, evaluation, baselines, implementation, and method, together with real-robot and qualitative results. It is organized as follows:\\

\begin{itemize}
    \setlength\itemindent{0.1em}
    \setlength\leftmargin{0pt}
    \renewcommand\labelitemi{}
    \setlength\itemsep{1pt}
    \item \hyperref[app:benchmark_and_task_details]{\textbf{A}~~Benchmark and Task Details}
    \item \hyperref[app:cosmos_policy]{\textbf{B}~~Cosmos Policy}
    \item \hyperref[app:evaluation_protocol_and_metrics]{\textbf{C}~~Evaluation Protocol and Metrics}
    \item \hyperref[app:details_of_baseline_methods]{\textbf{D}~~Details of Baseline Methods}
    \item \hyperref[app:implementation_details]{\textbf{E}~~Implementation Details}
    \item \hyperref[app:stage_wam_method_details]{\textbf{F}~~STAGE-WAM Method Details}
    \item \hspace{2em}\hyperref[app:anchor_details]{\textbf{F.1}~~Anchor Role: Training and Inference}
    \item \hspace{2em}\hyperref[app:disagreement_guided_resampling]{\textbf{F.2}~~Disagreement-Guided Resampling}
    \item \hyperref[app:real_robot_results]{\textbf{G}~~Real Robot Results}
    \item \hyperref[app:additional_results]{\textbf{H}~~Additional Results and Visualizations}
    \item \hspace{2em}\hyperref[app:task_wise_results]{\textbf{H.1}~~Per-Task Success Rates across Continual Steps}
    \item \hspace{2em}\hyperref[app:qual_compare_replay_quality]{\textbf{H.2}~~Qualitative Comparison of Replay Quality}
\end{itemize}

\section{Benchmark and Task Details}
\label{app:benchmark_and_task_details}

LIBERO \cite{liu2023libero} is a benchmark for lifelong robot manipulation that defines 130 language-conditioned tasks, designed to examine distribution shifts in object types, spatial arrangements, task goals, or a mixture of all three, and provides human-teleoperated demonstrations for every task. Following common practice, we evaluate on four ten-task suites. \texttt{LIBERO-Spatial} keeps the objects and goal fixed while varying the spatial layout, so that each task requires placing the same black bowl on a plate from a different location. \texttt{LIBERO-Object} keeps the layout and goal fixed while varying the object to be manipulated, with each task placing a different grocery item into a basket. \texttt{LIBERO-Goal} keeps the objects and layout fixed while varying the task goal. \texttt{LIBERO-Long} (also known as LIBERO-10), a subset of the LIBERO-100 suite, consists of long-horizon tasks that chain multiple sub-goals and vary objects, layouts, and goals simultaneously.\\

We evaluate on the four standard LIBERO evaluation suites described above, each comprising ten language-conditioned manipulation tasks. Training demonstrations are taken from the NVIDIA \texttt{LIBERO-Cosmos-Policy} dataset, which retains only successful trajectories.
Within each suite, LIBERO assigns every task a fixed \emph{task ID} from 0 to 9, which we use to refer to tasks throughout. Each suite is trained independently, with tasks introduced in LIBERO's canonical task-ID order. The base model $\theta_0$ is trained jointly on task IDs 0--5, which form the base task set $\mathcal{T}_0$. Each subsequent model $\theta_n$, $n\in\{1,\ldots,4\}$, is obtained by learning exactly one new task; thus $\theta_1$, $\theta_2$, $\theta_3$, and $\theta_4$ learn task IDs 6, 7, 8, and 9, respectively. Task IDs therefore identify tasks, whereas the model index $n$ reflects the order in which they are learned. \Cref{tab:libero_tasks_training_order} lists the instruction of each task and the order in which tasks are learned during continual learning.\\


\begin{figure}[!h]
\centering
\includegraphics[width=0.7\textwidth]{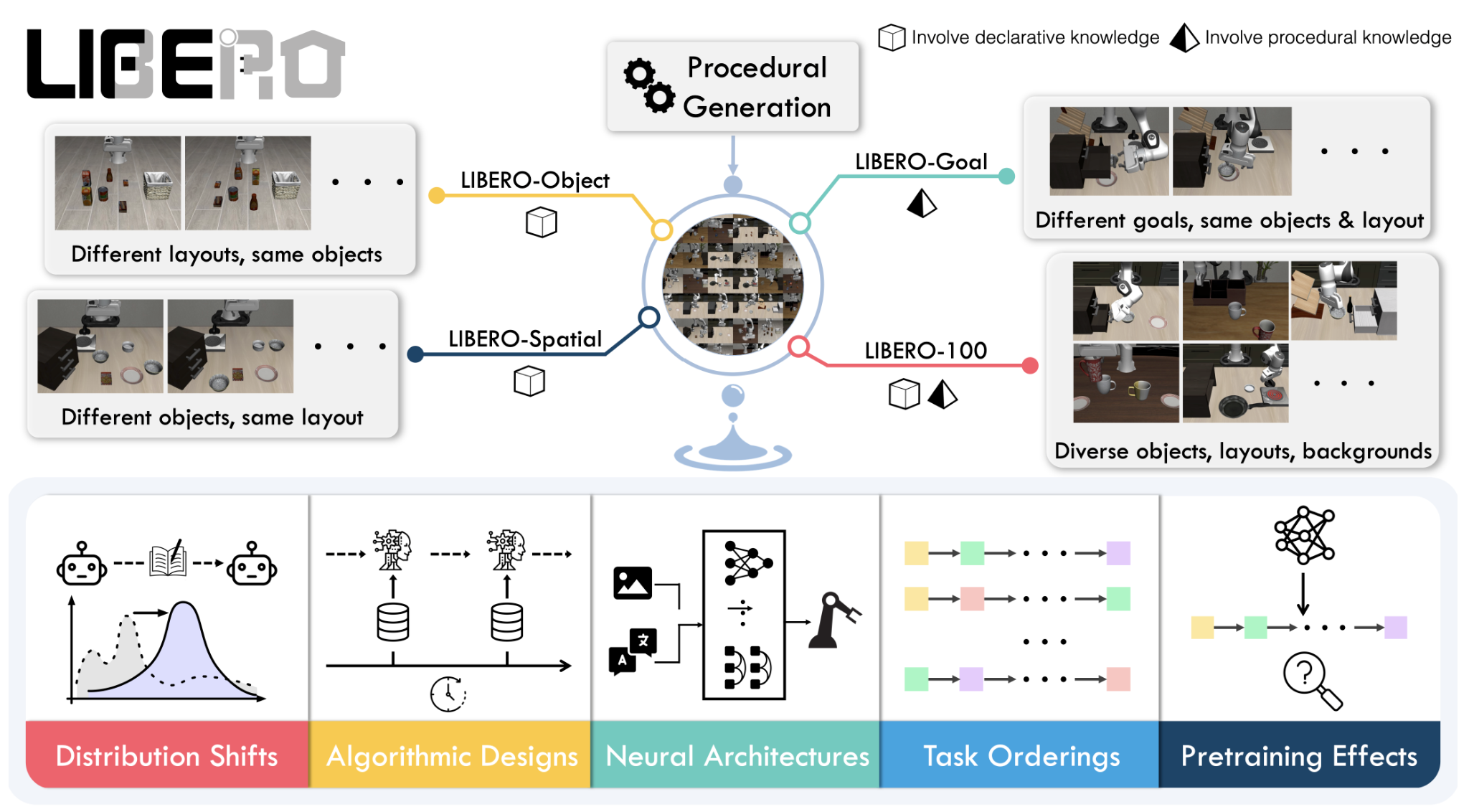}
\caption{\textbf{LIBERO Benchmark Overview.} Image Source: Liu \etal~\cite{liu2023libero}}
\label{fig:libero_overview}
\end{figure}

\begin{table*}[t]
\centering
\caption{\textbf{LIBERO Task Instructions and Training Order.} Within each of the four suites (LIBERO-Spatial, LIBERO-Object, LIBERO-Goal, and LIBERO-Long), the base model $\theta_0$ is trained jointly on task IDs 0--5; each subsequent model $\theta_n$, $n\in\{1,\ldots,4\}$, then learns one new task in a continual step, as described in \Cref{sec:method} of the main paper.}
\label{tab:libero_tasks_training_order}
\small
\setlength{\tabcolsep}{4pt}
\begin{tabularx}{\textwidth}{@{}c|c|c|>{\raggedright\arraybackslash\ttfamily\scriptsize}X@{}}
\toprule
 & \textsc{Model} & \textsc{Task ID} & \normalfont\small\textsc{Instruction} \\
\midrule
\multirow{10}{*}{\rotatebox[origin=c]{90}{{\textsc{LIBERO}-\textsc{SPATIAL}\quad\quad\quad}}}
& \multirow{6}{*}{$\theta_0$} & 0 & pick up the black bowl between the plate and the ramekin and place it on the plate \\
& & 1 & pick up the black bowl next to the ramekin and place it on the plate \\
& & 2 & pick up the black bowl from table center and place it on the plate \\
& & 3 & pick up the black bowl on the cookie box and place it on the plate \\
& & 4 & pick up the black bowl in the top drawer of the wooden cabinet and place it on the plate \\
& & 5 & pick up the black bowl on the ramekin and place it on the plate \\
\cmidrule(l){2-4}
& $\theta_1$ & 6 & pick up the black bowl next to the cookie box and place it on the plate \\
& $\theta_2$ & 7 & pick up the black bowl on the stove and place it on the plate \\
& $\theta_3$ & 8 & pick up the black bowl next to the plate and place it on the plate \\
& $\theta_4$ & 9 & pick up the black bowl on the wooden cabinet and place it on the plate \\
\midrule
\multirow{10}{*}{\rotatebox[origin=c]{90}{\textsc{LIBERO}-\textsc{OBJECT}}}
& \multirow{6}{*}{$\theta_0$} & 0 & pick up the alphabet soup and place it in the basket \\
& & 1 & pick up the cream cheese and place it in the basket \\
& & 2 & pick up the salad dressing and place it in the basket \\
& & 3 & pick up the bbq sauce and place it in the basket \\
& & 4 & pick up the ketchup and place it in the basket \\
& & 5 & pick up the tomato sauce and place it in the basket \\
\cmidrule(l){2-4}
& $\theta_1$ & 6 & pick up the butter and place it in the basket \\
& $\theta_2$ & 7 & pick up the milk and place it in the basket \\
& $\theta_3$ & 8 & pick up the chocolate pudding and place it in the basket \\
& $\theta_4$ & 9 & pick up the orange juice and place it in the basket \\
\midrule
\multirow{10}{*}{\rotatebox[origin=c]{90}{\textsc{LIBERO}-\textsc{GOAL}}}
& \multirow{6}{*}{$\theta_0$} & 0 & open the middle drawer of the cabinet \\
& & 1 & put the bowl on the stove \\
& & 2 & put the wine bottle on top of the cabinet \\
& & 3 & open the top drawer and put the bowl inside \\
& & 4 & put the bowl on top of the cabinet \\
& & 5 & push the plate to the front of the stove \\
\cmidrule(l){2-4}
& $\theta_1$ & 6 & put the cream cheese in the bowl \\
& $\theta_2$ & 7 & turn on the stove \\
& $\theta_3$ & 8 & put the bowl on the plate \\
& $\theta_4$ & 9 & put the wine bottle on the rack \\
\midrule
\multirow{10}{*}{\rotatebox[origin=c]{90}{\textsc{LIBERO}-\textsc{LONG}}}
& \multirow{6}{*}{$\theta_0$} & 0 & put both the alphabet soup and the tomato sauce in the basket \\
& & 1 & put both the cream cheese box and the butter in the basket \\
& & 2 & turn on the stove and put the moka pot on it \\
& & 3 & put the black bowl in the bottom drawer of the cabinet and close it \\
& & 4 & put the white mug on the left plate and put the yellow and white mug on the right plate \\
& & 5 & pick up the book and place it in the back compartment of the caddy \\
\cmidrule(l){2-4}
& $\theta_1$ & 6 & put the white mug on the plate and put the chocolate pudding to the right of the plate \\
& $\theta_2$ & 7 & put both the alphabet soup and the cream cheese box in the basket \\
& $\theta_3$ & 8 & put both moka pots on the stove \\
& $\theta_4$ & 9 & put the yellow and white mug in the microwave and close it \\
\bottomrule
\end{tabularx}
\end{table*}

\section{Cosmos Policy}
\label{app:cosmos_policy}
We instantiate the World-Action Model (WAM) with the \texttt{Cosmos Policy} architecture~\cite{kim2026cosmos} and training setup, retaining its tokenizer and denoising objective. Every model in our experiments, including all baselines, is initialized from the general-purpose video diffusion model \texttt{Cosmos-Predict2-2B-Video2World} \cite{nvidia2025cosmospredict2}, which is pretrained for video generation. The Cosmos Policy setup is then trained on top of this backbone from scratch in our experiments, so all task-specific knowledge, including that of the base tasks, is acquired from the demonstrations described in \Cref{app:benchmark_and_task_details}. The model represents current and future multi-view observations, proprioceptive states, and an action chunk within a shared latent sequence, conditioned on a task instruction. Images are encoded by a frozen video tokenizer, while proprioception and actions occupy dedicated latent frames; the text encoder also remains frozen. By varying which inputs are provided, the same model serves two roles: the \emph{policy} predicts actions and future observations from the current observation and instruction, while the \emph{world model} additionally conditions on actions to predict future observations. Both roles use a weighted denoising loss over their respective prediction targets. We neither train nor use the Cosmos Policy model's value prediction.\\

\begin{figure}[h]
\centering
\includegraphics[width=1.0\textwidth]{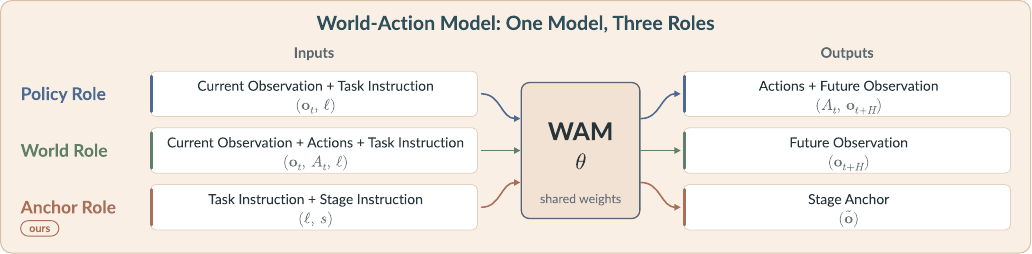}
\caption{\textbf{World-Action Model: One model, Three Roles.} A single WAM with shared parameters $\theta$ realizes three roles by varying which inputs are provided. The \emph{policy} role predicts an action chunk and the future observation $(\mathbf{A}_t,\mathbf{o}_{t+H})$ from the current observation and task instruction $(\mathbf{o}_t,\ell)$, and the \emph{world} role predicts the future observation $\mathbf{o}_{t+H}$ when additionally conditioned on the action chunk; both roles are inherited from \texttt{Cosmos Policy}~\cite{kim2026cosmos}. On top of these, we introduce the \emph{anchor} role, which generates an observation $\tilde{\mathbf{o}}$, comprising both camera views and the proprioceptive state, from the task instruction and a stage description $(\ell,s)$ alone. This extension requires no changes to the Cosmos Policy architecture.}
\label{fig:wam_roles}
\end{figure}

\noindent We extend this WAM with a third role, the \emph{anchor} role, which requires no architectural changes. Its only inputs are text: the task instruction and a short description of a task stage. Given these, the denoiser generates the latent frames of the current observation, namely the agent-view image, the wrist-view image, and the proprioceptive state, while all remaining latent frames are masked. The output is therefore a complete synthetic observation of the task at the specified stage, which serves as a starting point, or anchor, for replay. The anchor role shares all parameters with the policy and world roles, is trained jointly with them using a denoising loss over the generated observation frames, and is described in detail in \Cref{sec:stage_conditioned_replay_generation} of the main paper. An overview of the three roles is given in Figure \ref{fig:wam_roles}.\\

\begin{figure}[h]
    \centering
    \includegraphics[width=1.0\linewidth]{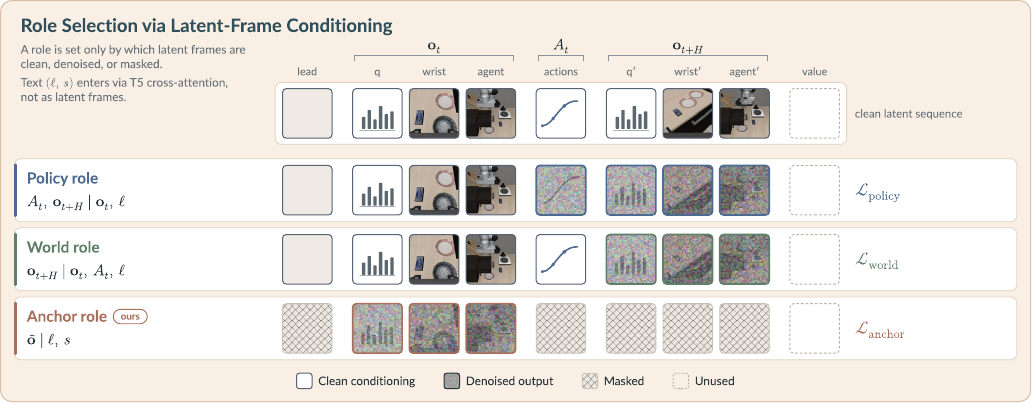}
    \caption{\textbf{Role Selection through Latent-Frame Conditioning.} A single world-action model (Cosmos-Policy) operates on a shared latent sequence (top) comprising a leading blank frame, the current observation $o_t$ (proprioception $q$, wrist view, and agent view), the action chunk $A_t$, the future observation $o_{t+H}$, and a value frame, which we neither train nor use. Each role is selected purely by which latent frames are provided as clean conditioning, which are denoised, and which are masked. In the \emph{policy} role, the model conditions on the current observation and task instruction $\ell$ and denoises the action chunk together with the future observation; in the \emph{world} role, it additionally conditions on the action chunk and denoises only the future observation. In the \emph{anchor} role, which we introduce, all frames except the current-observation slots are masked, and the model generates an anchor observation $\tilde{o}$ from the task instruction $\ell$ and stage description $s$ alone. Text inputs are not part of the latent sequence: the task instruction and stage description are encoded by the frozen T5 text encoder and injected through cross-attention in the diffusion transformer blocks. All roles share the same parameters, and the anchor role requires no change to the Cosmos Policy architecture. Each role is trained with its corresponding loss: $\mathcal{L}_{\mathrm{policy}}$, $\mathcal{L}_{\mathrm{world}}$, and $\mathcal{L}_{\mathrm{anchor}}$.}
    \label{fig:cosmos_latent_arrangement}
\end{figure}

\noindent \textit{Role Selection in the Latent Sequence.}
\Cref{fig:cosmos_latent_arrangement} illustrates how a single world-action model (\texttt{Cosmos Policy}) serves three roles without any change to its architecture. All roles operate on the same latent sequence, which comprises a leading frame, the current observation $o_t$ (proprioception $q$, wrist view, and agent view), the action chunk $A_t$, the future observation $o_{t+H}$, and a value frame that we neither train nor use. The role is determined solely by how these frames are treated: each frame is either provided as clean conditioning, denoised as an output, or masked. In the \emph{policy} role, the model conditions on the current observation and denoises the action chunk together with the future observation. In the \emph{world} role, it additionally conditions on the action chunk and denoises only the future observation. In the \emph{anchor} role, which we introduce, all frames except the current-observation slots are masked, so that the model generates an anchor observation $\tilde{o}$, consisting of both camera views and the proprioceptive state, without any visual input. Text inputs are not part of the latent sequence: the task instruction $\ell$, and for the anchor role also the stage description $s$, are encoded by the frozen T5 text encoder and injected through cross-attention in the diffusion transformer blocks. Since all three roles share the same parameters and differ only in their conditioning pattern, the anchor role is added by training on a new conditioning pattern rather than by introducing new modules, and each role is optimized with its corresponding loss: $\mathcal{L}_{\mathrm{policy}}$, $\mathcal{L}_{\mathrm{world}}$, and $\mathcal{L}_{\mathrm{anchor}}$.\\

\noindent \textit{No Prior Exposure to LIBERO.}
To rule out any prior exposure to the evaluation benchmark, we do not use any published Cosmos Policy checkpoints, since these are fine-tuned on robot demonstrations that include LIBERO. Instead, every model in our experiments, including STAGE-WAM and all baselines, is initialized from the general-purpose video diffusion model \texttt{Cosmos-Predict2-2B-Video2World}~\cite{nvidia2025cosmospredict2}, which is pretrained for video generation and has never been trained on LIBERO observations, demonstrations, or robot actions. The \texttt{Cosmos Policy} setup is then trained on top of this backbone from scratch in our experiments. Consequently, all knowledge of the LIBERO tasks, including the base tasks, is acquired solely from the training demonstrations described in \Cref{app:benchmark_and_task_details}, and every method starts from the same initialization with no task-specific knowledge.

\section{Evaluation Protocol and Metrics}
\label{app:evaluation_protocol_and_metrics}

This section details the procedure used to evaluate each model after every continual step and provides formal definitions of the metrics reported in the main paper.

\subsection{Evaluation Protocol}
\label{app:evaluation_protocol}

All methods are evaluated in closed loop in the LIBERO simulator under an identical protocol, so that differences in success rates reflect the methods themselves rather than evaluation settings.\\

\noindent \textit{Closed-Loop Evaluation.}
After each continual step, we evaluate the final checkpoint of that step, without any checkpoint selection, on every task learned so far. For the main results (Table~\ref{tab:main} of the main paper), each task is evaluated under a single evaluation seed (195), with 50 episodes per task initialized from LIBERO's default initial states (indices 0--49). Following standard practice, each episode begins with ten \texttt{no-op} steps\footnote{A \texttt{no-op} step is an action that leaves the robot stationary, executed so that objects settle under simulated physics after the scene is initialized; these steps are not counted toward the episode's action limit.}, after which the policy receives the task instruction, the agent-view and wrist-camera images, and the robot's proprioceptive state. Each policy query uses five action-denoising steps and predicts a chunk of $H=16$ actions, which the simulator executes open loop before the next query, unless the episode terminates earlier. Proprioception is normalized and predicted actions are unnormalized using the statistics fixed during base training. An episode is counted as successful when the simulator reports that the task goal has been reached, and as a failure if it reaches the action limit, set after the settling steps to 220 policy actions for LIBERO-Spatial, 280 for LIBERO-Object, 300 for LIBERO-Goal, and 520 for LIBERO-Long. Per-task success is the fraction of successful episodes among the 50 episodes evaluated under a given seed. All simulator evaluations use \texttt{MuJoCo EGL} rendering on \texttt{NVIDIA RTX PRO~6000} GPUs.\\

\noindent \textit{Ablation Seeds.}
While our main results use the default LIBERO initial states with a single evaluation seed (195), we evaluate ablations across three simulator seeds (195, 1195, and 2195). For each seed, we reset the LIBERO environment and sample 50 distinct initial object configurations per task, ensuring that different seeds yield different initial states while the full method and all ablation variants share identical configurations within each seed. All other settings match the main evaluation protocol: 50 episodes per task, 5 action-denoising steps, 16 executed actions per query, the same renderer, and the frozen evaluator and normalization statistics. We report the mean and standard deviation across the three seeds; because each model is trained once, this variance reflects evaluation stochasticity only.

\subsection{Evaluation Metrics}
In the continual setting, each method acquires new tasks one at a time. After each new task is learned, the resulting model is evaluated on that task and on all previously learned tasks. This answers two complementary questions, both using per-task success rates: how well each new task is learned, and how well previously learned tasks are retained as further tasks are added.

\paragraph{Notation.}
Let $n\in\{0,1,\ldots,N\}$ index the model $\theta_n$, where $\theta_0$ is the base model and $N=4$ is the final continual step. Each suite contains $J=10$ tasks with task IDs $j\in\{0,\ldots,J-1\}$: task IDs 0--5 are the base tasks, learned jointly by $\theta_0$, and each task ID $j\in\{6,\ldots,9\}$ is learned at step $n=j-5$. We write $R_{n,j}$ for the success rate, in percent, of $\theta_n$ on task $j$. The \emph{initial success} of task $j$ is its success rate immediately after it is learned,
\begin{equation}
R^{\mathrm{init}}_j=
\begin{cases}
R_{0,j}, & j\in\{0,\ldots,5\}\quad\text{(base tasks)},\\
R_{j-5,\,j}, & j\in\{6,\ldots,9\}\quad\text{(new tasks)},
\end{cases}
\end{equation}
and $\mathcal{S}_j$ denotes the set of \emph{later steps} at which task $j$ is re-evaluated, namely $\mathcal{S}_j=\{1,\ldots,N\}$ for base tasks and $\mathcal{S}_j=\{j-4,\ldots,N\}$ for new tasks.

\paragraph{Metrics.}
We summarize these success rates with three metrics adapted from LIBERO \cite{liu2023libero}, each addressing one aspect of continual learning: forward transfer (\textsc{fwt}) captures how well new tasks are learned, negative backward transfer (\textsc{nbt}) captures how much previously learned tasks are forgotten, and the area under the success-rate curve (\textsc{auc}) combines both into a single measure of overall performance. Unlike the original benchmark, which averages over intermediate checkpoints for \textsc{fwt} and selects the best checkpoint when evaluating earlier tasks, we compute all three metrics from the final checkpoint of each continual step. The formal definitions of \textsc{fwt}, \textsc{nbt}, and \textsc{auc} are as follows:
\begin{equation}
\begin{aligned}
\textsc{fwt} &= \frac{1}{J}\sum_{j=0}^{J-1} R^{\mathrm{init}}_j,\\[4pt]
\textsc{nbt} &= \frac{1}{J-1}\sum_{j=0}^{J-2}\frac{1}{|\mathcal{S}_j|}\sum_{n\in\mathcal{S}_j}\big(R^{\mathrm{init}}_j-R_{n,j}\big),\\[4pt]
\textsc{auc} &= \frac{1}{J}\sum_{j=0}^{J-1}\frac{1}{|\mathcal{S}_j|+1}\Big(R^{\mathrm{init}}_j+\sum_{n\in\mathcal{S}_j}R_{n,j}\Big).
\end{aligned}
\label{eq:continual_metrics}
\end{equation}
Thus, \textsc{fwt} is the average initial success over all tasks. \textsc{nbt} averages, for each task, the drop from its initial success over all later steps, and then averages these drops over tasks, in percentage points; task ID 9 is learned at the final step and has no later steps, so it is excluded. An improvement over the initial success counts as a negative drop, so lower \textsc{nbt} means less forgetting. \textsc{auc} averages each task's success from the step at which it is learned through the final step, with all tasks weighted equally, and is therefore high only when tasks are both learned well and retained. \textsc{fwt} and \textsc{auc} are reported in percent, with higher values being better.

\paragraph{Previous-Task Success.}
To track performance retention throughout continual learning, we
report previous-task success in \Cref{fig:forgetting} of main paper. At each
continual step $n\geq 1$, previous-task success is the mean success rate of the final checkpoint across all previously learned tasks, with each task weighted equally:
\begin{equation}
\frac{1}{|\{j:n\in\mathcal{S}_j\}|}
\sum_{j:\,n\in\mathcal{S}_j} R_{n,j}.  
\end{equation}

\noindent At the final step ($n=4$), this average covers task IDs 0--8.

\section{Details of Baseline Methods}
\label{app:details_of_baseline_methods}

All baselines are initialized from the same \texttt{Cosmos-Predict2-2B-Video2World} checkpoint as STAGE-WAM, as described in \Cref{app:cosmos_policy}. Sequential fine-tuning (SFT), elastic weight consolidation (EWC) \cite{kirkpatrick2017overcoming}, and experience replay (ER) \cite{rolnick2019experience} share our base model $\theta_0$ and our training pipeline, and each continual step uses the same budget of 250 updates with 1,920 examples per update.

\paragraph{Sequential Fine-Tuning (SFT).}
SFT trains all three roles (policy, world, and anchor) solely on the demonstrations of the current task, without any mechanism for retaining previous tasks. We include it as an experimental control that exposes the full extent of catastrophic forgetting and thus serves as a lower-bound reference for retention.

\paragraph{Elastic Weight Consolidation (EWC).}
EWC \cite{kirkpatrick2017overcoming} mitigates forgetting by discouraging changes to parameters that are important for previous tasks, while leaving less important parameters free to adapt to the new task. The importance of each parameter is estimated with the diagonal of the Fisher information matrix, which measures how sensitive the loss on previous tasks is to changes in that parameter. EWC augments the SFT objective with the quadratic penalty $\lambda P(\theta_n)$, where $
P(\theta_n)=\tfrac12\sum_{p}F_p\big(\theta_n[p]-\bar\theta[p]\big)^2;
$ 
$\theta_n$ is the model being trained at continual step $n$, $\bar\theta=\theta_{n-1}$ is the frozen model from the previous step, $p$ indexes the individual parameters of the network, $\theta_n[p]$ and $\bar\theta[p]$ denote the $p$-th parameter of each model, $F_p$ is its estimated Fisher importance, and $\lambda$ controls the strength of the penalty. Parameters with large $F_p$ are thus anchored close to their previous values, whereas parameters with small $F_p$ can change freely. After each continual step, $F$ is estimated on that step's tasks from the policy and world-model losses, using 50 microbatches of 8 examples (the anchor loss is not used), and accumulated with the previous estimate using a decay of $\gamma=0.9$, following online variant of EWC (Schwarz \etal, ICML 2018) . Rather than tuning $\lambda$ on success rates, we set it with a heuristic: the penalty should match the current-task loss at the end of a continual step. The calibration is performed once, on the first continual step ($n=1$) of LIBERO-Object. We measure $P(\theta_n)$ on the SFT checkpoints of that step after 50 and 100 updates, fit its growth with the number of updates $u$ as $P\propto u^{0.52}$, and extrapolate to $u=250$, obtaining $P_{250}=1.94\times10^{-9}$. We then set $\lambda=L_{\mathrm{task}}/P_{250}=3.65\times10^{6}$, where $L_{\mathrm{task}}=7.1\times10^{-3}$ is the mean policy and world-model loss of SFT over updates 91--100. The same $\lambda$ is used for every suite and continual step without recalibration.

\paragraph{Experience Replay (ER).}
ER \cite{rolnick2019experience} stores 10 real demonstrations of every previous task and replays them with a replay fraction of $\rho=\tfrac12$. Because it accesses real previous-task data, ER serves as a privileged reference rather than a directly comparable baseline. On LIBERO-Object, continual steps 2--4 of SFT and EWC and all continual steps of ER use microbatches of 4 without activation checkpointing, at the same effective batch size of 1,920; this changes only how examples are grouped into microbatches, not the training objective.

\paragraph{Recurrent Generative Replay (REGEN$^{\dagger}$ and REGEN).}
REGEN$^{\dagger}$ is our reproduction of REGEN \cite{govind2026world} using the authors' code and replay procedure. Since its replay rule requires a trained value head, REGEN$^{\dagger}$ uses its own base model, trained from the same initialization on task IDs 0--5 for the same 1,500 updates with 1,920 examples per update. REGEN$^{\dagger}$ is thus trained under our budget of 1,500 updates for base training $(n{=}0)$ and 250 updates per continual step $n\in\{1,2,3,4\}$, which is considerably shorter than the published recipe: the authors' code trains the base model for 10,000 updates and each continual step for 2,000 updates at the same effective batch size of 1,920, eight times our per-step budget. REGEN$^{\dagger}$ may therefore understate the performance of REGEN under its original budget; the results reported by the authors are listed separately as REGEN in Table~\ref{tab:main} of the main paper.\\

\noindent At each continual step, before the student is trained, the frozen previous model generates 30 replay trajectories per previous task to serve as training data. During this replay generation, each trajectory terminates when the value head signals success on three consecutive queries or when a step limit is reached (200 steps for LIBERO-Spatial, LIBERO-Object, and LIBERO-Goal, and 520 for LIBERO-Long). The student is then trained on the new demonstrations together with these rollouts. Whereas the published method seeds replay rollouts with observations of the current task, our reproduction seeds every rollout of a previous task with one of 30 stored real initial frames of that task. REGEN$^{\dagger}$ therefore has access to real previous-task observations, which STAGE-WAM never uses, and we treat it, like ER, as a privileged reference. Since REGEN$^{\dagger}$ also differs from STAGE-WAM in its base model, training pipeline, and replay rule, this constitutes a comparison of complete systems at equal update budgets rather than an isolation of individual components.

\section{Implementation Details}
\label{app:implementation_details}

This section describes the training configuration shared by all STAGE-WAM experiments; Table~\ref{tab:hyperparameters} summarizes the hyperparameters. Baseline-specific settings are given in \Cref{app:details_of_baseline_methods}.

\paragraph{Model and Initialization.}
All methods, including STAGE-WAM and the baselines, adopt the \texttt{Cosmos Policy} \cite{kim2026cosmos} architecture and training setup described in \Cref{app:cosmos_policy}, and are initialized from the general-purpose video diffusion model \texttt{Cosmos-Predict2-2B-Video2World} \cite{nvidia2025cosmospredict2}; no published Cosmos Policy checkpoints are used. The video tokenizer and the T5 text encoder are kept frozen, and all remaining parameters of the denoiser are trained. Observations consist of agent-view and wrist-view RGB images at a resolution of $3\times224\times224$ and a 9-dimensional proprioceptive state; actions are 7-dimensional, and each action chunk spans $H=16$ steps.

\paragraph{Optimization.}
We train with AdamW using a learning rate of $10^{-4}$, a linear warm-up from zero (50 updates for the base model, 20 per continual step) followed by a constant rate, weight decay of $0$, and gradient clipping at $1.0$, in bf16 precision with fp32 master weights. Each update uses a batch of 1{,}920 examples. The base model $\theta_0$ is trained jointly on the base tasks for 1{,}500 updates. Each continual step then consists of 250 updates, divided into a first round of 200 updates with uniform replay sampling and a second round of 50 updates with disagreement-guided resampling (\Cref{sec:disagreement_guided_resampling} of the main paper). The noise level $\sigma$ for the denoising losses is drawn from the backbone's training noise distribution, a hybrid of a log-normal with $\ln\sigma\sim\mathcal{N}(\ln 4,\,1.2^2)$ and a uniform on $[1,85]$, except for the anchor role on replay, which draws $\sigma$ log-uniformly from $[0.02,80]$.

\begin{table}[t]
\centering
\caption{\textbf{STAGE-WAM Hyperparameters.} Hyperparameters are grouped by component: model, optimization, replay generation, disagreement-guided resampling, and evaluation. All values are shared across the four LIBERO suites unless stated otherwise.}
\label{tab:hyperparameters}
\small
\renewcommand{\arraystretch}{1.1}
\begin{tabularx}{\linewidth}{@{}c | l | >{\raggedright\arraybackslash}X@{}}
\toprule
& \textsc{Hyperparameter} & \textsc{Value} \\
\midrule
\multirow{5}{*}{\rotatebox[origin=c]{90}{\footnotesize{Model}}}
& Architecture & \texttt{Cosmos Policy}  \\
& Backbone & \texttt{Cosmos-Predict2-2B-Video2World} \\
& Frozen Components & Video Tokenizer, T5 Text Encoder \\
& Image Resolution & $3\times224\times224$ \\
& Action Chunk Length $(H)$ & 16 \\
\midrule
\multirow{6}{*}{\rotatebox[origin=c]{90}{\footnotesize{Optimization}}}
& Optimizer & AdamW (\texttt{bf16}, \texttt{fp32} master weights), weight decay 0, grad. clipping 1.0 \\
& Training Seed & 195 \\
& Learning Rate / Schedule & $10^{-4}$; linear warm-up (50 base / 20 per continual step), then constant \\
& Batch Size & 1{,}920 \\
& \# of Updates for Base-training $(\theta_0)$  & 1{,}500 \\
& \# of Updates per Continual Step $(\theta_n)$ & 250 ~(200 for uniform sampling + 50 for disagreement-guided sampling) \\
& Replay Fraction $(\rho)$ & $1/2$ \\
\midrule
\multirow{4}{*}{\rotatebox[origin=c]{90}{\footnotesize{\shortstack{Replay\\Generation}}}}
& \# of Stages per Task $(M)$ & 5 (6--8 for LIBERO-Long, depending on the task complexity) \\
& \# of Anchors per Task--Stage Pair & 20 (100 per previous task) \\
& Rollout Length $K$ & 3  \\
& Denoising Steps (Anchor / Policy / World) Roles & 35 / 5 / 1 \\
\midrule
\multirow{6}{*}{\rotatebox[origin=c]{90}{\footnotesize{\shortstack{Disagreement\\Guided Resampling}}}}
& Training Rounds (per Continual Step $n$) & Round 1: 200 updates (uniform sampling only); Round 2: 50 updates (uniform sampling + disagreement guided sampling) \\
& Replay Mix in First Round & 100\% Uniform~~+~~0\%~~Disagreement-Guided~~~~~(for 200 updates) \\
& Replay Mix in Second Round & 25\%~~~Uniform~~+~75\% Disagreement-Guided~~~~~(for 50 updates)\\
& \# of Probe Anchors per Task--Stage Pair & 20 \\
& Probe Anchors vs.\ Replay Anchors & Used same $(\ell_i,s_{i,m})$ pair, but different seeds (replay: 0,~ probe: 5000) \\
& Denoising Steps for Disagreement Tracking & 5 (trajectories of last three steps are used) \\
\midrule
\multirow{7}{*}{\rotatebox[origin=c]{90}{\footnotesize{\shortstack{Evaluation}}}}
& \# of Episodes per Task & 50 \\
& Maximum Length of a Task Episode  (in simulator) & 220 (Spatial) / 280 (Object) / 300 (Goal) / 520 (Long)\\
& Actions Executed per Query & 16 \\
& Denoising Steps per Query & 5 \\
& Seed used for Main Results & 195 \\
& Seeds used for Ablative Analysis & 195, 1195, 2195 \\
& Renderer  & \texttt{EGL Rendering} \\\bottomrule
\end{tabularx}
\end{table}
\vspace{-2em}

\begin{figure}[!h]
\centering
\includegraphics[width=1\textwidth]{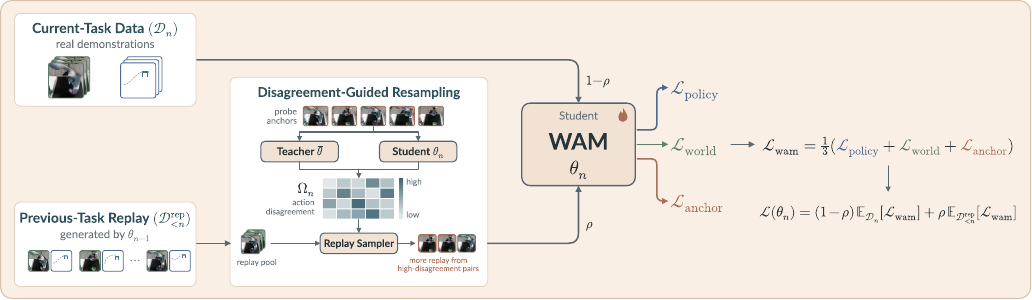}
\caption{\textbf{Student Training.} At continual step $n$, the student $\theta_n$ is trained on real demonstrations of the current task, $\mathcal{D}_n$, together with synthetic replay of all previous tasks, $\mathcal{D}^{\mathrm{rep}}_{<n}$, generated by the frozen teacher $\bar\theta=\theta_{n-1}$. Each training batch draws a fraction $1-\rho$ from $\mathcal{D}_n$ and a fraction $\rho$ from $\mathcal{D}^{\mathrm{rep}}_{<n}$. Training proceeds in two phases. During the first $r_1$ optimization steps, replay is sampled uniformly over task--stage pairs. During the remaining $r_2$ steps, replay is drawn by a sampler guided by the disagreement matrix $\Omega_n$, which is computed from the teacher--student action disagreement on probe anchors; task--stage pairs with higher disagreement are therefore rehearsed more frequently. Both data sources supervise the policy, world, and anchor roles, whose losses are averaged into $\mathcal{L}_{\mathrm{wam}}$ and combined in the overall objective $\mathcal{L}(\theta_n)$.}
\label{fig:student_training}
\end{figure}

\paragraph{Replay Generation.}
Each task is divided into $M=5$ stages (6--8 for LIBERO-Long, depending on the task), as described in \Cref{app:anchor_details}. At the start of each continual step, the frozen teacher $\bar\theta=\theta_{n-1}$ samples 20 anchors per task--stage pair (25 anchors per task--stage pair for LIEBRO-Long), using 35 denoising steps in its anchor role. Each anchor is then extended into a rollout of $K=3$ chunks by alternating the policy role, which samples an action chunk with 5 denoising steps, and the world role, which predicts the successor observation with a single denoising step. 

\paragraph{Disagreement-Guided Resampling.}
Each continual step is divided into two training rounds. The first round runs for 200 updates with replay sampled uniformly over task--stage pairs, and the second round continues for the remaining 50 updates with disagreement-guided resampling, keeping the optimizer state from the first round. Between the two rounds, the teacher samples 20 probe anchors per task--stage pair, conditioned on the same instruction and stage description $(\ell_i,s_{i,m})$ as the replay anchors but drawn with disjoint seeds (\texttt{replay:0}~,~\texttt{probe:5000}). On each probe anchor, teacher and student run five denoising steps from the same initial noise, and their action velocities are compared over the last three steps of this trajectory; each pair's disagreement is then normalized by the teacher's own sampling variability (\Cref{app:disagreement_guided_resampling}). In the second round, 75\% of replay draws follow the resulting disagreement scores $(\Omega_n)$ and the remaining 25\% are sampled uniformly; these probabilities are computed once from the model after 200 updates and held fixed for the rest of the round. We use two rounds because disagreement is only informative once the student has adapted to the new task: the first, uniform round produces the model whose forgetting is measured, and the second round spends the remaining updates where that model disagrees most with the teacher. We keep 25\% of replay draws uniform in the second round so that every task--stage pair stays covered and a few high-disagreement pairs cannot dominate the second round. An overview of disagreement-guided resampling within the student training pipeline is shown in \Cref{fig:student_training}.


\begin{table}[h]
\centering
\caption{\textbf{Compute cost on LIBERO-Object.} GPU-hours for STAGE-WAM and REGEN$^{\dagger}$ for base training and the full sequence of four continual steps, measured on 4 \texttt{NVIDIA RTX PRO~6000} GPUs. Task-stage labeling with the VLM is a one-time preprocessing cost.}
\label{tab:compute}
\small
\renewcommand{\arraystretch}{1.1}
\begin{tabularx}{1.0\linewidth}{@{}>{\raggedright\arraybackslash}X | c | c@{}}
\toprule
\textsc{Component} & \textsc{STAGE-WAM} & \textsc{REGEN$^{\dagger}$} \\
\midrule
Anchor generation from text & 2.1 & -- \\
Replay rollouts & 1.5 & 1.4 \\
Disagreement probe & 2.3 & -- \\
Training ($4\times250$ updates; 7.85 per continual step) & 31.4 & 31.4 \\
\midrule
\textit{Subtotal} & 37.3 & 32.8 \\
\midrule
Base-training Time & 47.1 & 46.9\\
VLM task-stage labeling (one-time, all 10 tasks) & 1.8 & -- \\
\midrule
\textbf{Total} & \textbf{86.2} & \textbf{79.7} \\
\bottomrule
\end{tabularx}
\end{table}

\paragraph{Compute.}
Training is performed on 4 \texttt{NVIDIA RTX PRO 6000} GPUs. Base training takes approximately 47.1 hours, and each continual step takes approximately 7.85 hours, excluding replay generation. Simulator evaluation uses \texttt{MuJoCo EGL} rendering on \texttt{NVIDIA RTX PRO 6000} GPUs. For additional details, refer to Table~\ref{tab:compute}.

\vspace{1cm}

\section{STAGE-WAM Method Details}
\label{app:stage_wam_method_details}

\subsection{Anchor Role: Training and Inference}
\label{app:anchor_details}

\paragraph{Anchor Role.}
The anchor role $p_\theta(\tilde{\vo}\,|\,\ell,s)$ enables STAGE-WAM to synthesize starting observations for replay at any stage of a previous task from text alone, namely the task instruction $\ell$ and the stage description $s$, without storing any observations of that task. It is realized by the same Cosmos Policy denoiser as the policy and world roles, without additional parameters or modules; what distinguishes it is only its conditioning pattern in the latent sequence. In the policy and world roles, the model receives a real current observation as clean conditioning. In the anchor role, it receives no visual or proprioceptive input at all: every latent frame that does not belong to the generated observation is masked, and the model must produce a complete observation, consisting of the agent-view image, the wrist-view image, and the proprioceptive state, from text alone. Below, we describe how the anchor role is conditioned, trained, retained across continual steps, and used at inference to generate anchors for replay.

\paragraph{Anchor Role: Text Conditioning.}
The anchor role is conditioned on a single prompt $c_{i,m}$ that combines the instruction $\ell_i$ of task $i$ with the description $s_{i,m}$ of its \mth~stage, following the template\\

\noindent {\small\texttt{~~Task: $\langle\ell_i\rangle$. Progress phase $\langle m\rangle$ of $\langle M\rangle$: $\langle s_{i,m}\rangle$. Generate a synchronized robot observation.}}\\

\noindent This prompt is encoded by the frozen T5 text encoder and enters the denoiser through cross-attention, exactly as the task instruction does in the policy and world roles. Including the stage index and the total number of stages, in addition to the stage description, tells the model where in the task the requested observation lies, which helps distinguish stages with similar descriptions. During training, the prompt is instantiated with each frame's smoothed stage label $m^\star_t$; during replay generation, it is instantiated for every stage of every previous task.

\paragraph{Anchor Role: Training on Real Demonstrations.}
The anchor role is learned from the demonstrations of a task while they are available: during base training for the base tasks, and at continual step $n$ for the task introduced at that step. Before training on a task begins, every frame of its demonstrations is assigned a \emph{stage label}, $m\in\{1,2,\dots,M\}$ , as described in the following paragraph on the VLM judge. Each labeled frame then forms one anchor-role training example: the prompt $c_{i,m}$ built from the frame's stage label $m$ serves as conditioning, and the frame's two camera views and proprioceptive state serve as the denoising target. The target frames are noised with a noise level drawn from the backbone's training distribution, and the model is trained to recover them with the anchor loss $\mathcal{L}_{\mathrm{anchor}}$, the weighted denoising error over the generated observation frames. Anchor-role examples are trained jointly with policy and world-role examples, with the three roles drawn in equal proportion within each batch, so that all roles are learned by a single set of parameters.

\paragraph{Anchor Role: Retention across Continual Steps.}
Once a task's demonstrations are discarded, its anchor role can no longer be trained on real frames, yet the model must still be able to generate anchors for that task at every later continual step. STAGE-WAM retains this ability through anchor rehearsal: at continual step $n$, the anchors that the frozen teacher $\bar\theta=\theta_{n-1}$ generates for each previous task serve as targets for the student's anchor role, together with the same prompts $c_{i,m}$ used to generate them. Anchor rehearsal uses the same loss as anchor training on real data. The student thus learns to generate anchors for the new task from its real demonstrations while preserving anchor generation for all previous tasks, and becomes the teacher that generates anchors for all tasks, including the newly learned one, at the next continual step.

\paragraph{Inference: Generating Anchors for Replay.}
At the start of each continual step, the frozen teacher generates anchors for every task--stage pair $(i,m)$ of the previous tasks, using only the instruction and stage description stored in the continual cache. For each pair, sampling starts from pure Gaussian noise in the observation frames and runs 35 denoising steps conditioned on $\{\ell_i,s_{i,m}\}$ alone; no image or proprioceptive input of the task is provided at any point. The denoised latents are decoded by the frozen video tokenizer into the agent-view and wrist-view images, and the proprioceptive frame is mapped back to the proprioceptive state. We generate 20 anchors per task--stage pair (25 for LIBERO-Long), using a fixed range of sampling seeds so that replay anchors are disjoint from the probe anchors used for disagreement-guided resampling (\Cref{app:disagreement_guided_resampling}).

\paragraph{Anchor Role: From Anchors to Replay.}
Each generated anchor is a synthetic observation $\tilde{\vo}$ of a previous task at a specified stage. It has no paired real observation and is never used to reset the simulator; instead, it serves purely as the starting point of a short rollout in which the teacher alternates between its policy and world roles for $K=3$ action chunks, as described in \Cref{sec:teacher_rollouts} of the main paper. The anchors themselves are also added to the replay set as targets for anchor rehearsal. Because anchors can be generated at any stage directly, replay of late stages does not require first generating the preceding trajectory, which is what bounds the autoregressive depth of every replayed transition.

\paragraph{Task Stage Descriptions.}
Each task $i$, with instruction $\ell_i$, is divided into $M$ semantic stages, and each stage $m$ is assigned a short hand-written description $s_{i,m}$, such as \texttt{the gripper is approaching the butter at its initial position}. Tasks in LIBERO-Spatial, LIBERO-Object, and LIBERO-Goal have $M=5$ stages, while tasks in LIBERO-Long have $M=8$ stages if they involve two objects and $M=6$ otherwise. \Cref{tab:stage_descriptions} lists the stage descriptions of three representative tasks, one each from LIBERO-Object, LIBERO-Goal, and LIBERO-Long. All stage descriptions, code, and models are publicly available at \url{https://youssef-ghallab.github.io/STAGE-WAM/}.

\begin{table}[t]
\centering
\caption{\textbf{Examples of Task Stage Descriptions.} Stage descriptions $(s_{i,m})$ used in the anchor prompt for three example tasks, one each from LIBERO-Object, LIBERO-Goal, and LIBERO-Long.}
\label{tab:stage_descriptions}
\footnotesize
\setlength{\tabcolsep}{4pt}
\renewcommand{\arraystretch}{1.2}
\begin{tabularx}{\linewidth}{@{}c>{\raggedright\arraybackslash\ttfamily\scriptsize}X@{}}
\toprule
$m$ & \normalfont\footnotesize Stage Description $(s_{i,m})$ \\
\midrule
\multicolumn{2}{@{}l}{\textbf{LIBERO-Object}, task ID 6: \texttt{pick up the butter and place it in the basket} ($M=5$)} \\
\midrule
1 & The gripper is approaching the butter at its initial position. \\
2 & The gripper is close to or beginning to contact the butter. \\
3 & The gripper is grasping and beginning to lift the butter. \\
4 & The gripper is carrying the butter toward the basket. \\
5 & The butter is approaching or entering its final position in the basket. \\
\midrule
\multicolumn{2}{@{}l}{\textbf{LIBERO-Goal}, task ID 3: \texttt{open the top drawer and put the bowl inside} ($M=5$)} \\
\midrule
1 & The gripper is approaching the top drawer handle. \\
2 & The gripper is opening the top drawer. \\
3 & The top drawer is open and the gripper is approaching, grasping, or lifting the bowl. \\
4 & The gripper is carrying the bowl toward the open top drawer. \\
5 & The bowl is approaching or entering its final position inside the top drawer. \\
\midrule
\multicolumn{2}{@{}l}{\textbf{LIBERO-Long}, task ID 2: \texttt{turn on the stove and put the moka pot on it} ($M=6$)} \\
\midrule
1 & The gripper is approaching the stove knob; the burner is off and the moka pot stands beside the stove. \\
2 & The gripper is turning the stove knob, but the burner is not glowing red yet. \\
3 & The burner is on and glowing red; the gripper is approaching the moka pot. \\
4 & The gripper is grasping and lifting the moka pot beside the lit stove. \\
5 & The gripper is carrying the moka pot toward the red burner. \\
6 & The gripper is lowering the moka pot onto the red burner. The stove is on and the moka pot is on it. \\
\bottomrule
\end{tabularx}
\end{table}

\paragraph{Task Stage Labeling with a VLM Judge.}
Training the anchor role requires each demonstration frame of task $i$ to be annotated with the stage $m\in\{1,\ldots,M\}$ it depicts. We obtain these annotations with a vision-language model used as a \emph{judge} (\texttt{Qwen3.8-27B}), which assigns a raw stage label $\hat m_t$ to every fourth frame of each training demonstration task episode. For each query, the judge is prompted with the instruction $\ell_i$, the stage descriptions $\{s_{i,m}\}_{m=1}^{M}$, and one real reference frame pair (third-person and wrist views) per stage, followed by the query frame pair; all images are resized to $512\times512$. The judge reasons before answering (thinking mode, temperature 1.0, top-$p$ 0.95, top-$k$ 20, at most 4,096 new tokens), and the raw label is the stage with the highest probability at the answer position; if no answer can be parsed, the frame is left unlabeled and filled in during smoothing. Since successful demonstrations progress through the stages in order, we then smooth isolated labeling errors near stage boundaries in two steps per episode. First, a short run of frames whose labels are lower than equal labels on both sides is raised to that label. Second, we fit the non-decreasing stage sequence that changes the fewest labels,
\begin{equation}
    m^\star_{1:T}=\operatorname*{arg\,min}_{1\le m_1\le\cdots\le m_T\le M}\;\sum_{t=1}^{T}\mathbf{1}\big[m_t\neq\hat m_t\big],
    \label{eq:monotone}
\end{equation}
where the sum runs over labeled frames. We solve \Cref{eq:monotone} exactly by dynamic programming over stages, breaking ties with the judge's answer probabilities, so that a single low-confidence spike is lowered rather than all subsequent frames being raised. Each remaining unlabeled frame takes the label of the nearest labeled frame, with ties resolved toward the earlier frame. The resulting labels $m^\star_t$ define the prompt $c_{i,m}$ for each frame's anchor-role training example; neither the raw nor the smoothed labels are ground truth. The reference frames shown to the judge for a task are drawn only from that task's own demonstrations, so labeling a task uses no data from any other task. For efficiency, labeling is performed once as a preprocessing step for all tasks of a suite; however, the labels of each task are used only to train the anchor role while that task's demonstrations are available, namely during base training for the base tasks and at the continual step at which each new task is learned, and they are discarded together with the demonstrations afterward. Replay generation uses only the text prompts stored in the continual cache. \\

\noindent \Cref{tab:vlm_prompt} shows the full VLM judge prompt, together with the stage descriptions it contains for one LIBERO-Spatial task. Rather than the short stage descriptions $s_{i,m}$ used in the anchor prompt, the judge receives longer descriptions $s^{\mathrm{judge}}_{i,m}$ written specifically for labeling. Each describes the gripper's interaction and the state of the relevant objects, and marks the boundary to neighboring stages, for example whether the bowl has left its starting position or is already above the plate. The prompt asks the judge to compare the query frame with the reference frames and to use both views: the wrist view reveals grasp and contact, while the third-person view shows how far the object has traveled. The judge answers with a single stage index. On LIBERO-Spatial, the judge labels 13{,}318 frames and returns a parsable answer for 99.6\% of them. Its raw labels agree with a division of each episode into $M$ equal time bins on 68\% of frames exactly and on 98\% within one stage; this measures the consistency between two labelings rather than labeling accuracy.

\begin{table}[t]
\centering
\caption{\textbf{VLM Judge Prompt.} (a)~The full prompt used for stage labeling, where $\langle\cdot\rangle$ marks text filled in per task and $\langle \mathrm{image}\rangle$ marks an inserted frame. (b)~The stage descriptions $s^{\mathrm{judge}}_{i,m}$ filled in for one LIBERO-Spatial task. These descriptions are longer than the stage descriptions $s_{i,m}$ used in the anchor prompt and explicitly state where each stage ends. The prompt as run uses the word ``phase'' for stage.}
\label{tab:vlm_prompt}
\footnotesize
\setlength{\tabcolsep}{6pt}
\renewcommand{\arraystretch}{1.2}
\begin{tabularx}{\linewidth}{@{}c>{\raggedright\arraybackslash}X@{}}
\toprule
\multicolumn{2}{@{}l}{\textbf{(a) VLM Judge Prompt}} \\
\midrule
\multicolumn{2}{@{}p{\linewidth}@{}}{\ttfamily\raggedright
A robot arm performs a tabletop task in simulation.\\
Task: \textrm{$\langle\ell_i\rangle$}.\\
A successful demonstration passes through $M$ progress phases:\\
\hspace*{1em}1. \textrm{$\langle s^{\mathrm{judge}}_{i,1}\rangle$}\\
\hspace*{1em}2. \textrm{$\langle s^{\mathrm{judge}}_{i,2}\rangle$}\\
\hspace*{1em}\vdots\\
\hspace*{1em}$M$. \textrm{$\langle s^{\mathrm{judge}}_{i,M}\rangle$}\\[3pt]
Below are reference examples from other successful demonstrations of this task, one per phase. Each reference shows the third-person camera view followed by the wrist camera mounted on the gripper.\\[3pt]
Reference for phase $m$ (third-person view, then wrist view): $\langle \mathrm{image}\rangle$~$\langle \mathrm{image}\rangle$~~ \text{\textit{repeated for} $m\in\{1,2,\dots,M\}$}\\[3pt]
Now the moment to judge (third-person view, then wrist view):\\ $\langle \mathrm{image}\rangle$~$\langle \mathrm{image}\rangle$\\[3pt]
Which phase does this moment show? Compare it with the references and use both views: the wrist camera shows grasp and contact, the third-person view shows where the object, drawer and destination are. Pay attention to whether the object has moved from its starting position and how far along its path it is. The references show typical examples; the scene details and robot pose can differ.\\
If the moment seems to fall between phases, choose the single closest phase.\\
Give your final answer as a single digit from 1 to $M$.} \\
\midrule
\multicolumn{2}{@{}p{\linewidth}@{}}{\textbf{(b) Stage Descriptions in the Judge Prompt} for the LIBERO-Spatial Task $(\ell_i)$: \texttt{pick up the black bowl next to the ramekin and place it on the plate}} \\
{} \\
$m$ & Stage Descriptions $s^{\mathrm{judge}}_{i,m}$ \\
\midrule
1 & \texttt{The gripper is empty and moving toward the black bowl next to the ramekin, still far from it; both black bowls are at their starting positions (the other one next to the cookie box)}. \\
2 & \texttt{The gripper is at the black bowl next to the ramekin (above it or around its rim, possibly closing on it), but the bowl has not moved from its starting position.} \\
3 & \texttt{The gripper holds the black bowl that was next to the ramekin, which has just been lifted off the table; it is still close to its starting position.} \\
4 & \texttt{The gripper holds the black bowl from next to the ramekin, clearly away from where it started, and moves it toward the plate, not yet above the plate; the other black bowl is still next to the cookie box.} \\
5 & \texttt{The black bowl from next to the ramekin is above, being lowered onto, or resting on the plate; the gripper still holds it or has opened; the other black bowl is still next to the cookie box.} \\
\bottomrule
\end{tabularx}
\end{table}

\subsection{Disagreement-Guided Resampling}
\label{app:disagreement_guided_resampling}

\paragraph{Goal.}
When the student learns a new task, forgetting of previous tasks is typically concentrated on a few task--stage pairs rather than spread evenly across them. Disagreement-guided resampling therefore directs more replay toward the pairs affected most. Since no data from previous tasks is stored, forgetting cannot be measured directly; instead, we use the disagreement matrix $\Omega_n=[\omega_{i,m}]$ introduced in \Cref{sec:disagreement_guided_resampling} of the main paper as a proxy, whose entry $\omega_{i,m}$ quantifies how far the student's policy has drifted from the teacher's on task--stage pair $(i,m)\in\mathcal{C}_{<n}$. With slight abuse of notation, we write $(i,m)\in\mathcal{C}_{<n}$ to denote a task--stage pair whose instruction $\ell_i$ and stage description $s_{i,m}$ are stored in the continual cache $\mathcal{C}_{<n}$; the cache itself contains these texts, not merely their indices. While the main paper describes disagreement-guided resampling at a high level, this section details how the disagreement matrix is computed and how the resampler converts it into sampling probabilities for the second round of each continual step.

\paragraph{Overview of the Procedure.}
Training of the student $\theta_n$ at continual step $n$ is split into two rounds. The first round runs $r_1=200$ updates with replay sampled uniformly over task--stage pairs from $\mathcal{D}^{\mathrm{rep}}_{<n}$. Uniform sampling is needed at this point because the student is initialized from the teacher, so the two models make identical predictions at the start of the step and their disagreement carries no information. After the first round, the student has adapted to the new task, and we construct the disagreement matrix in three steps: we measure the raw teacher--student disagreement on probe anchors (Equation \ref{eq:divergence}), measure the teacher's own sampling variability on the same anchors (Equation \ref{eq:noise_floor}), and combine the two into a normalized disagreement score for each pair (Equation \ref{eq:pair_weight}). The resampler then converts these scores into sampling probabilities (Equation \ref{eq:pair_prob}) for the remaining $r_2=50$ updates.

\paragraph{Probe Anchors.}
Disagreement is measured on \emph{probe anchors}: for each task--stage pair $(i,m)\in\mathcal{C}_{<n}$, the teacher generates a set $\mathcal{V}_{i,m}$ of 20 anchors from the instruction $\ell_i$ and stage description $s_{i,m}$, using the same procedure as for replay anchors but with disjoint sampling seeds. Disagreement is thus evaluated on observations that are independent of the replay data $\mathcal{D}^{\mathrm{rep}}_{<n}$ on which the student has been trained.

\paragraph{Raw Disagreement.}
To compare the action predictions of teacher and student on a probe anchor, we adopt the vector-field disagreement (VFD) of R\"omer \etal~\cite{romer2026uncertainty}, which compares two velocity fields along each other's sampling paths. For a probe anchor $\tilde{\vo}\in\mathcal{V}_{i,m}$, the teacher $\bar\theta$ and the student $\theta_n$ each run the five-step policy sampler from the same initial noise. Let $\mathbf{x}^{\psi}_{\kappa}$ denote the noisy latent sequence at sampler step $\kappa$ on the path generated by model $\psi\in\{\bar\theta,\theta_n\}$, and let $\hat{\mathbf{A}}_{\phi}(\mathbf{x}^{\psi}_{\kappa})\in\mathbb{R}^{16\times7}$ denote the clean action-chunk prediction of model $\phi\in\{\bar\theta,\theta_n\}$ at that state; conditioning on the anchor, the task instruction, and the noise level is left implicit. Using the final three sampler steps, collected in $\mathcal{K}$, we define the raw disagreement
\begin{equation}
    d(\tilde{\vo})
    =
    \frac{1}{2|\mathcal{K}|}
    \sum_{\kappa\in\mathcal{K}}
    \sum_{\psi\in\{\bar\theta,\theta_n\}}
    \gamma_\kappa
    \left\|
        \hat{\mathbf{A}}_{\bar\theta}(\mathbf{x}^{\psi}_{\kappa})
        -
        \hat{\mathbf{A}}_{\theta_n}(\mathbf{x}^{\psi}_{\kappa})
    \right\|_2^2,
    \qquad
    \gamma_\kappa=\sigma_\kappa^{-1}\big(1+\sigma_\kappa^{-1}\big)^2,
    \label{eq:divergence}
\end{equation}
where $\sigma_\kappa$ is the noise level at step $\kappa$. Evaluating both models on both sampling paths covers the states visited by either sampler, so disagreement is detected even where the two paths diverge. 

\paragraph{Teacher Sampling Variability.}
Some task--stage pairs are inherently more variable than others, for example when several action chunks are equally valid, so a large raw disagreement does not by itself indicate forgetting. To make disagreement comparable across pairs, we measure the teacher's own sampling variability on the same anchor: the teacher runs the sampler from two independent initial noise draws, producing clean action predictions $\hat{\mathbf{A}}^{(1)}_{\bar\theta,\kappa}$ and $\hat{\mathbf{A}}^{(2)}_{\bar\theta,\kappa}$, and we compute
\begin{equation}
    f(\tilde{\vo})
    =
    \frac{1}{|\mathcal{K}|}
    \sum_{\kappa\in\mathcal{K}}
    \gamma_\kappa
    \left\|
        \hat{\mathbf{A}}^{(1)}_{\bar\theta,\kappa}
        -
        \hat{\mathbf{A}}^{(2)}_{\bar\theta,\kappa}
    \right\|_2^2.
    \label{eq:noise_floor}
\end{equation}
Since the two predictions come from independent sampling paths of the same model, $f$ measures how much the teacher's actions vary by chance, providing a reference scale for the raw disagreement.

\paragraph{Disagreement Matrix.}
For each task--stage pair, we aggregate the raw disagreement and the teacher's variability over its probe anchors, and define the normalized disagreement score as their ratio,
\begin{equation}
    \omega_{i,m} =
    \frac{\sum_{\tilde{\vo}\in\mathcal{V}_{i,m}} d(\tilde{\vo})}
         {\sum_{\tilde{\vo}\in\mathcal{V}_{i,m}} f(\tilde{\vo})},
    \label{eq:pair_weight}
\end{equation}
for a positive denominator. The scores of all pairs form the disagreement matrix $\Omega_n=[\omega_{i,m}]$, with rows indexed by previous tasks and columns by stages. A score of one indicates disagreement comparable to the teacher's own variability, while larger values indicate drift beyond it. Since disagreement can also arise from beneficial policy changes or from imperfect generated anchors, $\omega_{i,m}$ is a proxy for forgetting rather than an error estimate.

\paragraph{Resampling in the Second Round.}
For the remaining $r_2=50$ updates, let $\pi^{\mathrm{unif}}_{i,m}$ denote the probability that pair $(i,m)$ receives under uniform sampling. With nonnegative scores and a positive total, the resampler draws replay pairs with probability
\begin{equation}
    p_{i,m} =
    \beta\,\pi^{\mathrm{unif}}_{i,m}
    + (1-\beta)
    \frac{\omega_{i,m}}
         {\sum_{(i',m')\in\mathcal{C}_{<n}}\omega_{i',m'}},
    \label{eq:pair_prob}
\end{equation}
where the uniform floor $\beta=1/4$ guarantees every pair a minimum sampling rate: 25\% of replay draws remain uniform, while 75\% are proportional to the disagreement scores. In suites where every task has the same number of stages, $\pi^{\mathrm{unif}}_{i,m}=1/|\mathcal{C}_{<n}|$; on LIBERO-Long, where tasks have six or eight stages, the uniform component assigns equal total probability to each previous task, divided evenly among its stages. The probabilities are computed once per continual step, held fixed for the second round, and govern policy, world, and anchor rehearsal alike. The replay fraction remains $\rho=1/2$, with equal proportions of the three rehearsal objectives, as in the first round. The procedure requires neither stored data from previous tasks nor simulator success labels.

\section{Real Robot Results}
\label{app:real_robot_results}

\begin{figure}[!bh]
    \centering
    \includegraphics[width=0.5\linewidth]{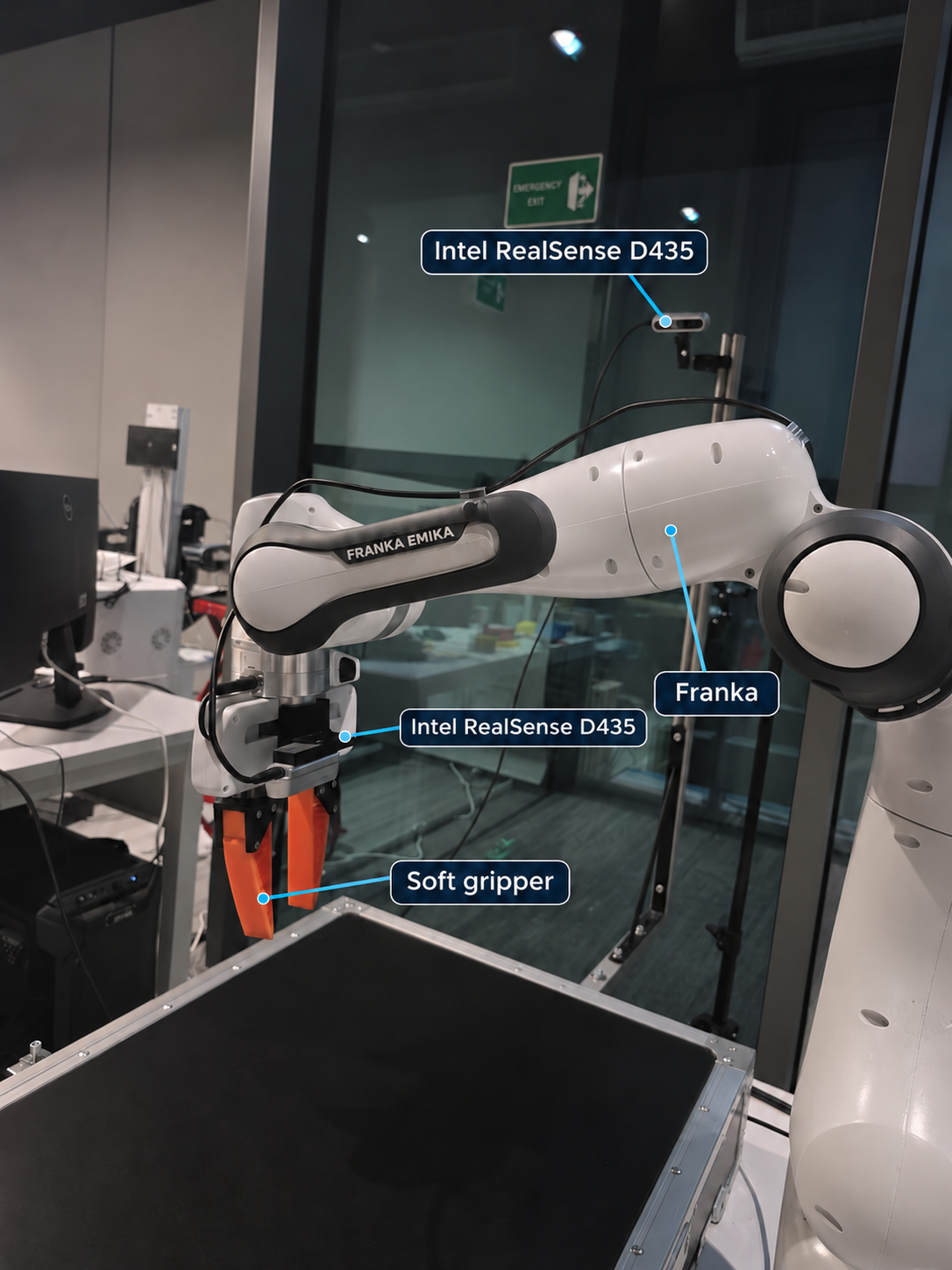}
    \caption{Experimental setup showing the \texttt{FRANKA} robotic arm equipped with a soft gripper and two \texttt{Intel RealSense D435} cameras (for wrist view and agent view).}
    \label{fig:experimental-setup}
\end{figure}

\paragraph{Experimental Setup.}
As shown in \Cref{fig:experimental-setup}, we use a \texttt{FRANKA} robotic arm equipped with a soft gripper for manipulation. Two \texttt{Intel RealSense D435} cameras provide visual observations: a fixed external camera captures the agent view of the workspace, while a wrist-mounted camera captures the wrist view of the gripper and its immediate surroundings. We evaluate continual learning on a sequence of three tabletop manipulation tasks. The base model $\theta_0$ is trained on \texttt{bowl stacking}, and two continual steps then add \texttt{placing fruits on a plate} and \texttt{cube stacking}; after each step, every task learned so far is evaluated.

\paragraph{Training Details.}
Real-robot experiments use the same model and training code as the simulation experiments, with the settings listed in \Cref{tab:real_hyperparameters}. The base model $\theta_0$ is first trained on the base task (bowl stacking) for 3{,}000 updates, and each subsequent continual step then trains on one new task for 1{,}200 updates, with an effective batch size of 672 (4 GPUs $\times$ micro-batch 14 $\times$ 12 gradient-accumulation steps). Actions are end-effector delta poses with an absolute binary gripper command, and the 7-dimensional Franka state replaces the 9-dimensional LIBERO state. One demonstration per task is held out for development. At each continual step, the student is trained on the current task together with replay of the previous tasks, using six equally weighted loss terms: the policy, world, and anchor roles on current-task demonstrations, and policy, world, and anchor rehearsal on replay. This is equivalent to the simulation setting with replay fraction $\rho=1/2$. Replay anchors are generated by the teacher for every stage of each previous task, with stages labeled by the VLM judge (4 stages for bowl stacking and 6 for placing fruits on a plate), and 60 anchors per task--stage pair. Demonstrations contain a median of 730 actions per episode; for REGEN$^{\dagger}$, replay rollouts are therefore allowed up to 784 actions. All real-robot runs use a single training seed (0). Results are shown in \Cref{fig:real_robot}.

\paragraph{Evaluation Details.}
Each task is evaluated over 10 episodes. An episode is counted as successful if the robot completes the task within 1{,}440 actions, which corresponds to 90 action chunks of 16 actions each. Episodes that do not finish within this budget are counted as failures. At every step the policy predicts an action chunk, and all 16 actions of the chunk are executed open-loop before the next prediction. Action-chunk prefetching is enabled during evaluation all other hyperparameters follow \Cref{tab:hyperparameters} unless stated otherwise.

\begin{table}[h]
\centering
\caption{\textbf{Real-robot Hyperparameters.} Values not listed are the same as in \Cref{tab:hyperparameters}.}
\label{tab:real_hyperparameters}
\small
\renewcommand{\arraystretch}{1.1}
\begin{tabularx}{\linewidth}{@{}c | l | >{\raggedright\arraybackslash}X@{}}
\toprule
& \textsc{Hyperparameter} & \textsc{Value} \\
\midrule
\multirow{4}{*}{\rotatebox[origin=c]{90}{\footnotesize Optimization}}
& \# of Updates for Base Training $(\theta_0)$ & 3{,}000 \\
& \# of Updates per Continual Step $(\theta_n)$ & 1{,}200 \\
& Effective Batch Size & 672 (4 GPUs $\times$ micro-batch 14 $\times$ 12 accumulation steps) \\
& Optimizer / Learning Rate & AdamW, $10^{-4}$; linear warm-up (20 updates), then constant \\
\midrule
\multirow{3}{*}{\rotatebox[origin=c]{90}{\footnotesize Data}}
& Action Space & End-effector delta pose, absolute binary gripper command \\
& Proprioceptive State & 7-dimensional Franka state \\
& Held-out Development Episodes & 1 per task \\
\midrule
\multirow{4}{*}{\rotatebox[origin=c]{90}{\footnotesize \shortstack{Replay}}}
& Loss Mixture per Continual Step & Equal weights for current-task policy, world, and anchor roles and for policy, world, and anchor rehearsal on replay (equivalent to $\rho=\tfrac12$) \\
& \# of Stages per Task $(M)$ & 4 (bowl stacking), 6 (placing fruits on a plate) \\
& \# of Anchors per Task--Stage Pair & 60 \\
& Anchor Sampling & 35 denoising steps, $\sigma$ floor 1, seeds starting from 1000 \\
\midrule
& Training Seed & 0 \\
\bottomrule
\end{tabularx}
\end{table}

\section{Additional Results and Visualizations}
\label{app:additional_results}

\subsection{Per-Task Success Rates across Continual Steps}
\label{app:task_wise_results}

\Cref{tab:task_wise_libero} reports the success rate on every learned task after each continual step. Across all four suites, both methods learn each new task comparably well, but differ markedly in retention. On LIBERO-Spatial, REGEN$^{\dagger}$ loses performance on all base tasks after the first continual step and continues to decline, whereas STAGE-WAM retains most of its performance, with moderate drops on a few tasks only at the final step. On LIBERO-Object, REGEN$^{\dagger}$ fluctuates across steps and forgets some tasks entirely, while STAGE-WAM remains near its initial performance on almost all tasks, with forgetting confined to a single task. On LIBERO-Goal, REGEN$^{\dagger}$ collapses on several tasks immediately after the first continual step and recovers only erratically, whereas STAGE-WAM preserves most tasks, with forgetting concentrated on a small subset. The contrast is strongest on the long-horizon LIBERO-Long suite, where REGEN$^{\dagger}$ forgets nearly all previous tasks by the final step, while STAGE-WAM retains most of them, apart from one task that degrades at the last step. Consistent with the motivation for disagreement-guided resampling, the forgetting that remains for STAGE-WAM is concentrated on a few tasks rather than spread evenly across them.

\begin{table*}[!h]
\centering
\caption{\textbf{Task-Wise Success Rates (\%) on (a)~LIBERO-Spatial, (b)~LIBERO-Object, (c)~LIBERO-Goal, and (d)~LIBERO-Long.}
Each entry reports the success rate (\%) of model $\theta_n$ on a given task ID, where $\theta_0$ denotes the base model obtained after base training on task IDs 0--5, and $\theta_1$ through $\theta_4$ denote the models after continual steps 1 through 4, each of which learns one new task (task IDs 6--9, respectively). Reading along a row shows how a task's success evolves as subsequent tasks are learned; the first entry in each row is its initial success, and ``--'' marks tasks not yet learned. Success rates are computed from 50 episodes per task under evaluation seed 195.}
\label{tab:task_wise_libero}
\footnotesize
\setlength{\tabcolsep}{4pt}
\renewcommand{\arraystretch}{1.12}

\begin{minipage}[t]{0.49\textwidth}
\centering
\textbf{(a) LIBERO-Spatial}\\[3pt]
\renewcommand{\arraystretch}{1.12}
\begin{tabular}{c|*{5}{w{c}{1.5em}}|*{5}{w{c}{1.5em}}}
\toprule
 & \multicolumn{5}{c|}{\textsc{REGEN}$^{\dagger}$}
 & \multicolumn{5}{c}{\textsc{STAGE-WAM} (ours)} \\
\cmidrule(lr){2-6}\cmidrule(lr){7-11}
\textsc{Task ID}~$\downarrow$ & $\theta_0$ & $\theta_1$ & $\theta_2$ & $\theta_3$ & $\theta_4$ & $\theta_0$ & $\theta_1$ & $\theta_2$ & $\theta_3$ & $\theta_4$ \\
\midrule
0 & 92 & 74 & 56 & 54 & 62 & 94 & 82 & 88 & 100 & 80 \\
1 & 94 & 58 & 60 & 58 & 42 & 94 & 84 & 84 & 86 & 68 \\
2 & 90 & 62 & 44 & 46 & 32 & 90 & 70 & 72 & 88 & 40 \\
3 & 86 & 58 & 66 & 56 & 14 & 86 & 82 & 92 & 84 & 58 \\
4 & 94 & 56 & 62 & 52 & 64 & 94 & 90 & 78 & 82 & 88 \\
5 & 98 & 74 & 62 & 56 & 56 & 96 & 82 & 82 & 100 & 88 \\
6 & -- & 88 & 90 & 86 & 78 & -- & 88 & 92 & 98 & 90 \\
7 & -- & -- & 94 & 84 & 88 & -- & -- & 94 & 90 & 96 \\
8 & -- & -- & -- & 100 & 88 & -- & -- & -- & 100 & 100 \\
9 & -- & -- & -- & -- & 84 & -- & -- & -- & -- & 84 \\
\bottomrule
\end{tabular}
\end{minipage}\hfill
\begin{minipage}[t]{0.49\textwidth}
\centering
\textbf{(b) LIBERO-Object}\\[3pt]
\renewcommand{\arraystretch}{1.12}
\begin{tabular}{c|*{5}{w{c}{1.5em}}|*{5}{w{c}{1.5em}}}
\toprule
 & \multicolumn{5}{c|}{\textsc{REGEN}$^{\dagger}$}
 & \multicolumn{5}{c}{\textsc{STAGE-WAM} (ours)} \\
\cmidrule(lr){2-6}\cmidrule(lr){7-11}
\textsc{Task ID}~$\downarrow$ & $\theta_0$ & $\theta_1$ & $\theta_2$ & $\theta_3$ & $\theta_4$ & $\theta_0$ & $\theta_1$ & $\theta_2$ & $\theta_3$ & $\theta_4$ \\
\midrule
0 & 94 & 96 & 94 & 94 & 72 & 100 & 90 & 100 & 100 & 100 \\
1 & 100 & 54 & 62 & 44 & 82 & 100 & 100 & 94 & 96 & 100 \\
2 & 100 & 84 & 88 & 90 & 100 & 98 & 100 & 100 & 100 & 100 \\
3 & 96 & 68 & 86 & 82 & 96 & 92 & 98 & 86 & 50 & 46 \\
4 & 100 & 92 & 52 & 10 & 0 & 98 & 88 & 92 & 100 & 100 \\
5 & 100 & 62 & 90 & 64 & 84 & 96 & 98 & 64 & 76 & 100 \\
6 & -- & 100 & 98 & 92 & 70 & -- & 100 & 100 & 100 & 100 \\
7 & -- & -- & 98 & 78 & 42 & -- & -- & 100 & 100 & 98 \\
8 & -- & -- & -- & 100 & 100 & -- & -- & -- & 100 & 98 \\
9 & -- & -- & -- & -- & 100 & -- & -- & -- & -- & 96 \\
\bottomrule
\end{tabular}
\end{minipage}

\vspace{15pt}

\begin{minipage}[t]{0.49\textwidth}
\centering
\textbf{(c) LIBERO-Goal}\\[3pt]
\renewcommand{\arraystretch}{1.12}
\begin{tabular}{c|*{5}{w{c}{1.5em}}|*{5}{w{c}{1.5em}}}
\toprule
 & \multicolumn{5}{c|}{\textsc{REGEN}$^{\dagger}$}
 & \multicolumn{5}{c}{\textsc{STAGE-WAM} (ours)} \\
\cmidrule(lr){2-6}\cmidrule(lr){7-11}
\textsc{Task ID}~$\downarrow$ & $\theta_0$ & $\theta_1$ & $\theta_2$ & $\theta_3$ & $\theta_4$ & $\theta_0$ & $\theta_1$ & $\theta_2$ & $\theta_3$ & $\theta_4$ \\
\midrule
0 & 96 & 52 & 76 & 70 & 66 & 98 & 100 & 86 & 100 & 100 \\
1 & 98 & 82 & 26 & 44 & 58 & 100 & 90 & 86 & 98 & 98 \\
2 & 90 & 0 & 6 & 12 & 44 & 96 & 96 & 88 & 76 & 66 \\
3 & 80 & 0 & 0 & 0 & 0 & 70 & 82 & 52 & 46 & 46 \\
4 & 100 & 100 & 34 & 34 & 58 & 100 & 96 & 92 & 98 & 98 \\
5 & 100 & 38 & 8 & 28 & 0 & 98 & 96 & 92 & 96 & 96 \\
6 & -- & 88 & 22 & 18 & 12 & -- & 92 & 70 & 60 & 36 \\
7 & -- & -- & 98 & 0 & 62 & -- & -- & 100 & 96 & 90 \\
8 & -- & -- & -- & 96 & 78 & -- & -- & -- & 100 & 100 \\
9 & -- & -- & -- & -- & 94 & -- & -- & -- & -- & 80 \\
\bottomrule
\end{tabular}
\end{minipage}\hfill
\begin{minipage}[t]{0.49\textwidth}
\centering
\textbf{(d) LIBERO-Long}\\[3pt]
\renewcommand{\arraystretch}{1.12}
\begin{tabular}{c|*{5}{w{c}{1.5em}}|*{5}{w{c}{1.5em}}}
\toprule
 & \multicolumn{5}{c|}{\textsc{REGEN}$^{\dagger}$}
 & \multicolumn{5}{c}{\textsc{STAGE-WAM} (ours)} \\
\cmidrule(lr){2-6}\cmidrule(lr){7-11}
\textsc{Task ID}~$\downarrow$ & $\theta_0$ & $\theta_1$ & $\theta_2$ & $\theta_3$ & $\theta_4$ & $\theta_0$ & $\theta_1$ & $\theta_2$ & $\theta_3$ & $\theta_4$ \\
\midrule
0 & 94 & 24 & 58 & 12 & 12 & 98 & 92 & 98 & 86 & 76 \\
1 & 100 & 34 & 52 & 12 & 50 & 94 & 92 & 76 & 80 & 64 \\
2 & 88 & 42 & 22 & 12 & 0 & 76 & 66 & 72 & 74 & 4 \\
3 & 100 & 16 & 14 & 14 & 8 & 94 & 94 & 98 & 82 & 68 \\
4 & 82 & 18 & 2 & 0 & 0 & 86 & 82 & 68 & 74 & 76 \\
5 & 100 & 52 & 74 & 34 & 0 & 100 & 96 & 94 & 96 & 100 \\
6 & -- & 80 & 24 & 0 & 0 & -- & 86 & 82 & 88 & 78 \\
7 & -- & -- & 84 & 40 & 10 & -- & -- & 92 & 100 & 100 \\
8 & -- & -- & -- & 44 & 0 & -- & -- & -- & 64 & 68 \\
9 & -- & -- & -- & -- & 94 & -- & -- & -- & -- & 82 \\
\bottomrule
\end{tabular}
\end{minipage}
\end{table*}

\subsection{Qualitative Comparison of Replay Quality}
\label{app:qual_compare_replay_quality}

\begin{figure*}[!h]
\centering
\includegraphics[width=\textwidth]{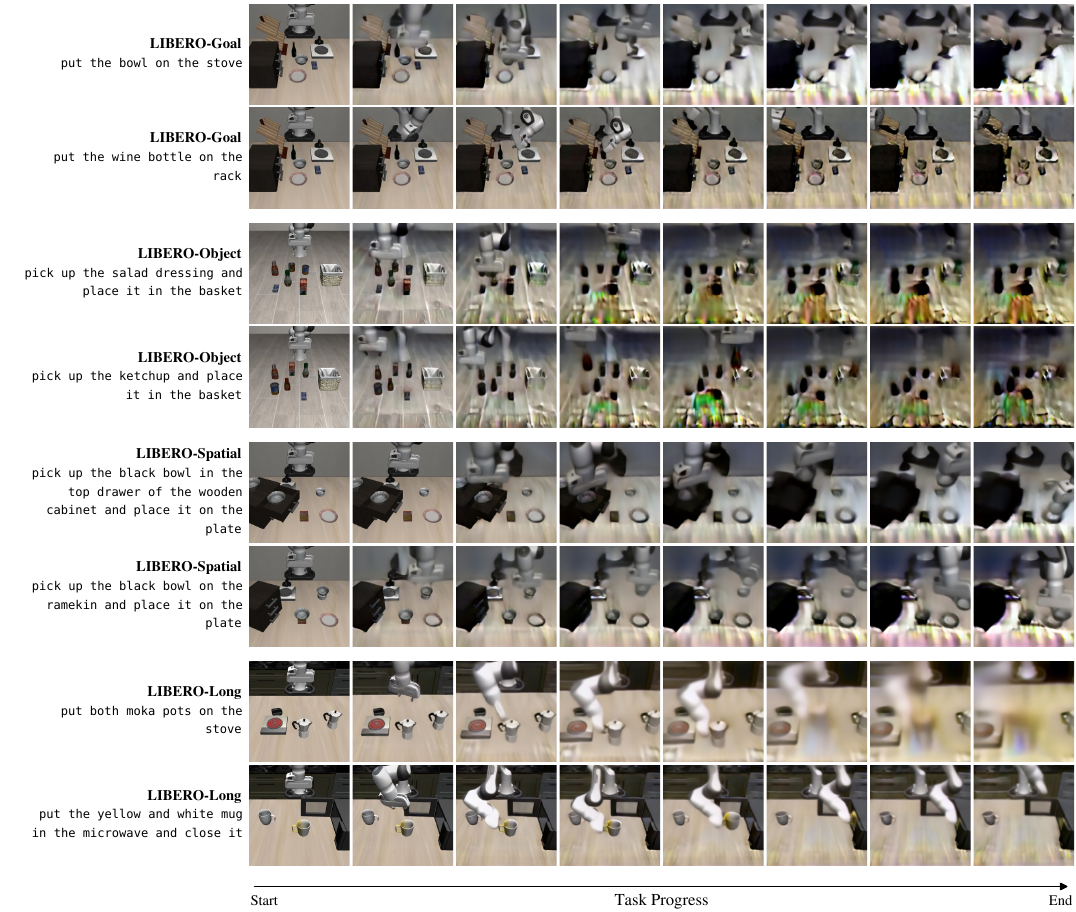}
\caption{\textbf{Qualitative Replay Rollouts of REGEN$^{\dagger}$ on LIBERO.} Replay trajectories generated by the final REGEN$^{\dagger}$ model $\theta_4$, after all ten tasks of each suite have been learned, for two tasks from each of the four suites. Each rollout starts from a stored real initial frame ($t=0$, first column) and proceeds autoregressively, with each predicted observation fed back as the next input; columns show frames sampled at intervals from the start to the end of the rollout. As errors compound along the rollout, visual quality degrades noticeably: the scene becomes blurred, objects lose their shape or disappear, the robot arm is distorted, and later frames become increasingly inconsistent with the task, so that the later stages of each task are replayed with the lowest fidelity. The degradation is most pronounced for the long-horizon LIBERO-Long tasks, where objects dissolve almost entirely by the end of the rollout.}
\label{fig:qual_regen_rollouts_libero}
\end{figure*}

\begin{figure*}[!h]
\centering
\includegraphics[width=\textwidth]{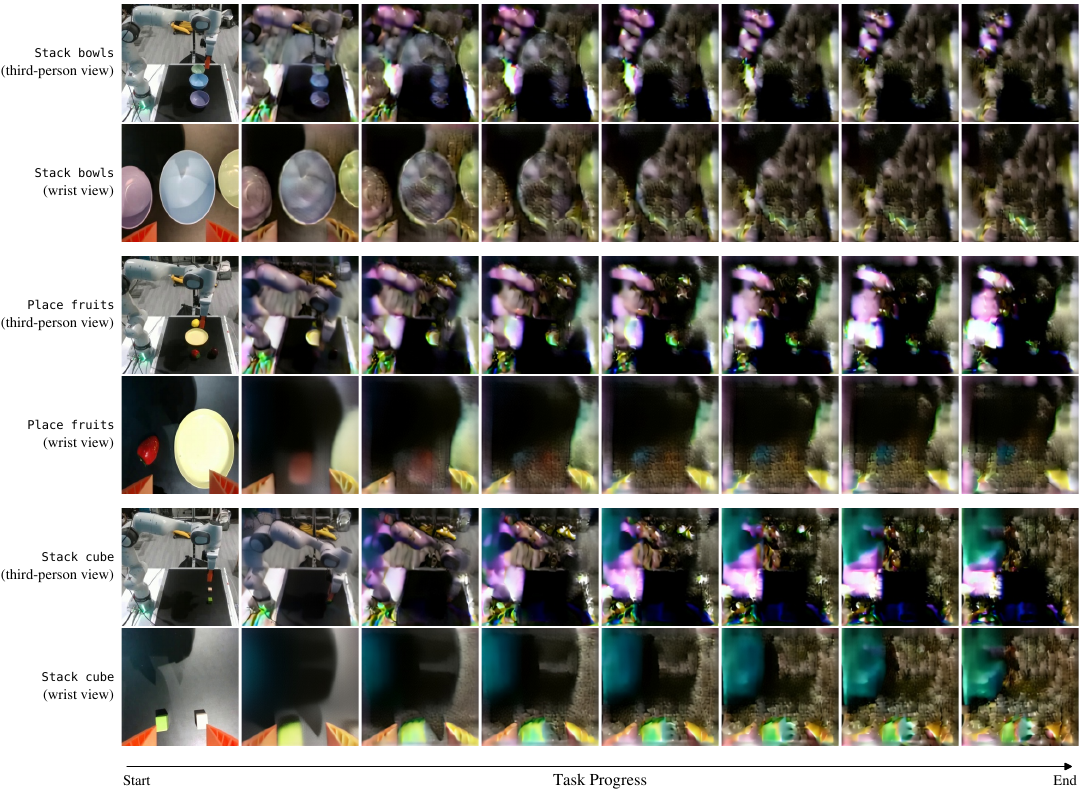}
\caption{\textbf{Qualitative Replay Rollouts of REGEN$^{\dagger}$ on the Real Robot.} Replay trajectories generated by the final REGEN$^{\dagger}$ model on the Franka setup, after all three tasks (\texttt{bowl stacking}, \texttt{placing fruits on a plate}, and \texttt{cube stacking}) have been learned, shown in both the third-person and wrist views. Each rollout starts from a stored real initial frame ($t=0$, first column) and proceeds autoregressively up to the replay limit of 784 actions, with each predicted observation fed back as the next input; columns show frames sampled at regular intervals from the start to the end of the rollout. Degradation grows with generation depth: colors shift, textures dissolve into artifacts, and the objects and robot arm become unrecognizable, so that the wrist view in particular loses all task-relevant content. Since real-robot episodes are long, with a median of 730 actions per demonstration, most of each replayed trajectory is generated after this degradation has set in.}
\label{fig:qual_regen_rollouts_real}
\end{figure*}

\begin{figure*}[!h]
\centering
\includegraphics[width=\textwidth]{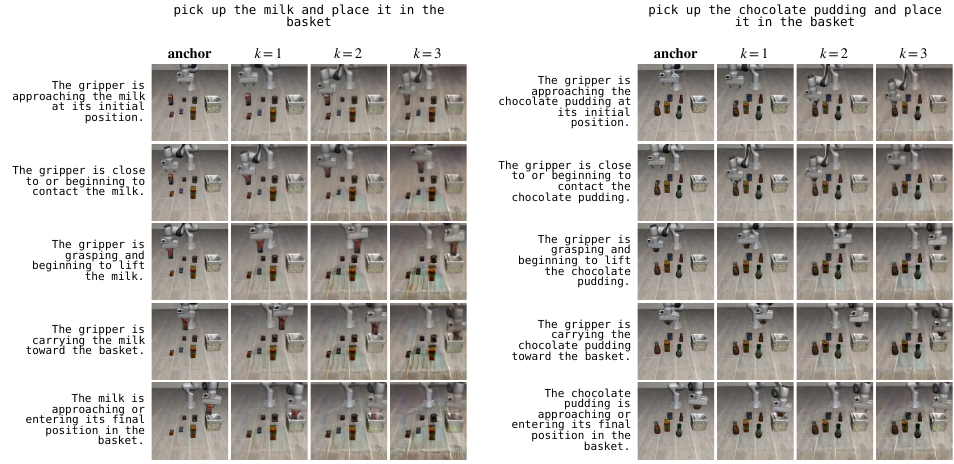}
\caption{\textbf{Generated Anchors and Local Rollouts of STAGE-WAM on LIBERO-Object.} Anchors and rollouts for two tasks, \texttt{pick up the milk and place it in the basket} (left) and \texttt{pick up the chocolate pudding and place it in the basket} (right), generated by the model after final continual step $(\theta_4)$. Each row corresponds to one task stage: the anchor (first column) is generated from text alone, conditioned on the task instruction $\ell_i$ and the stage description $s_{i,m}$ shown on the left, without any image or proprioceptive input. The following columns show the observations predicted after each of $K=3$ consecutive action chunks of 16 actions ($k=1,2,3$), obtained by alternating the policy and world roles starting from the anchor. The anchors are consistent with their stage descriptions, progressing from approaching the object to placing it in the basket, and visual quality is preserved over the short rollouts, since each rollout starts from a freshly generated anchor rather than from the end of a long autoregressive chain.}
\label{fig:qual_anchor_rollouts_object_stage4}
\end{figure*}

\begin{figure*}[t]
\centering
\includegraphics[width=\textwidth]{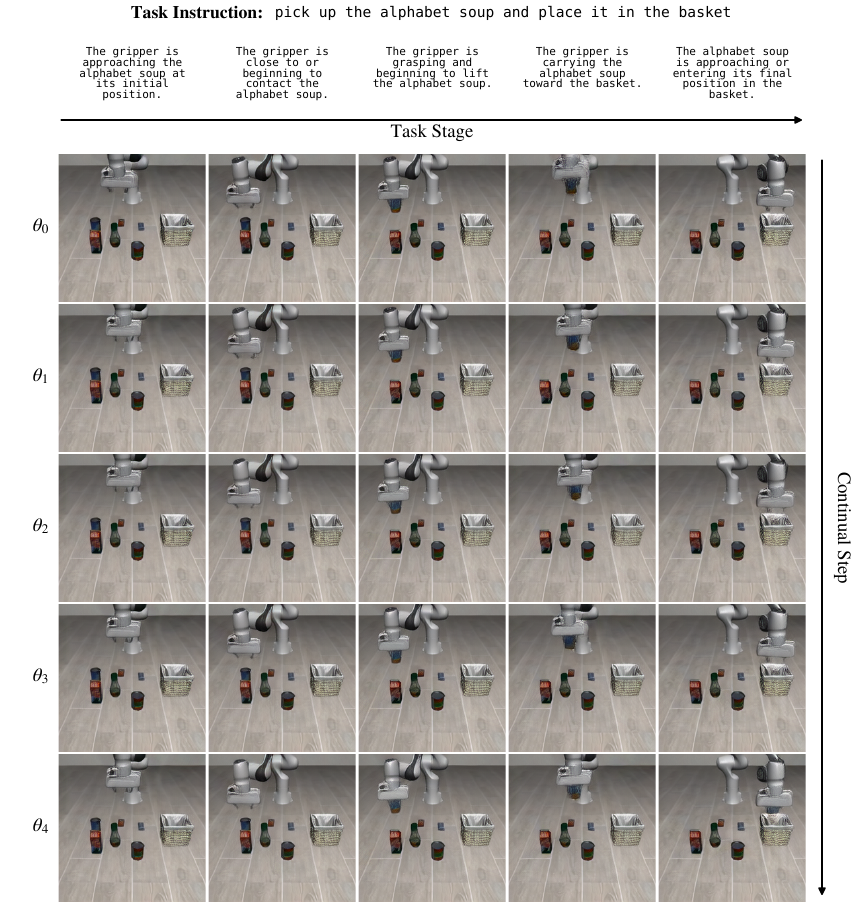}
\caption{\textbf{STAGE-WAM Anchors Generated from Text for One LIBERO-Object Task across Continual Steps.} Anchors (agent view) generated by STAGE-WAM for the base task \texttt{pick up the alphabet soup and place it in the basket}, with one column per task stage and one row per model: $\theta_0$ denotes the base model, and $\theta_1$ through $\theta_4$ the models after continual steps 1 through 4. Each anchor is generated from the task instruction and stage description alone, shown above each column. All rows use the same prompts and the same noise seed, so differences between rows reflect only the model that generates them. Since this task is learned during base training, its demonstrations are never seen again; rows $\theta_1$ through $\theta_4$ therefore show how well STAGE-WAM retains anchor generation through anchor rehearsal alone. The anchors remain consistent with their stage descriptions and visually stable across all four continual steps.}
\label{fig:qual_anchors_object_task0}
\end{figure*}

We visualize the replay generated by REGEN$^{\dagger}$ and STAGE-WAM to illustrate how the two approaches differ in replay quality. \Cref{fig:qual_regen_rollouts_libero,fig:qual_regen_rollouts_real} show replay rollouts of REGEN$^{\dagger}$ on LIBERO and on the real robot, respectively: since each trajectory is generated autoregressively from the initial frame over the full task horizon, visual quality degrades steadily, and later task stages become barely recognizable. In contrast, \Cref{fig:qual_anchor_rollouts_object_stage4} shows that STAGE-WAM generates stage-consistent anchors from text and extends each with only a short rollout, preserving visual quality at every task stage. Finally, \Cref{fig:qual_anchors_object_task0} tracks the anchors that STAGE-WAM generates for a single base task across all continual steps: although the task's demonstrations are discarded after base training, its anchors remain consistent with their stage descriptions and visually stable from $\theta_0$ to $\theta_4$, showing that anchor generation is retained through anchor rehearsal alone.

\end{document}